\documentclass[11pt]{article}

\usepackage[final]{acl}

\usepackage{times}
\usepackage{latexsym}

\usepackage[T1]{fontenc}

\usepackage[utf8]{inputenc}

\usepackage{microtype}

\usepackage{inconsolata}

\usepackage{graphicx}
\graphicspath{{Images/}}

\usepackage{todonotes}
\usepackage{tabularx}
\usepackage{amsmath}
\usepackage{amssymb}
\usepackage{booktabs}
\usepackage{makecell}
\usepackage{float}

\usepackage{xurl}
\usepackage{tikz}
\usetikzlibrary{positioning}
\usepackage{subcaption}

\title{Sparse Importance Is Not a Sparse Decomposition: A~Routing-Consistency~Check~for~Parameter~Decomposition}

\author{Knud Rasmus Sønderbek \and Danial Namazifard \and Lukas Galke Poech\\
  Department of Mathematics and Computer Science \\ 
  University of Southern Denmark, Odense \\
  \texttt{knudsoenderbek@gmail.com, danial@imada.sdu.dk, galke@imada.sdu.dk} 
}

\begin{document}
\maketitle

\begin{abstract}
Parameter decomposition methods aim to express a trained network as a sum of subcomponents, each corresponding to a distinct mechanism. Stochastic Parameter Decomposition (SPD) learns a causal importance function over rank-one subcomponents, and the sparsity of that assignment is read as evidence that a mechanism has been isolated. This evidence is never checked against the parameters it describes. We introduce an \emph{importance--routing consistency check}, which tests an importance assignment against the learned weights by measuring what each subcomponent reads, writes, and routes into downstream subcomponents; the routing term needs only the weights and exposes cross-layer structure that SPD defers to post-hoc clustering. Alongside toy models, we evaluate it on the \emph{Toy Model of Geometry}, a setting whose target function is determined by no one-dimensional projection of its inputs, so rank-one subcomponents are insufficient by construction. Across three importance functions, a relational Softmax--entropy variant produces near one-hot assignments over subcomponents remaining distributed across features: sparse importance does not entail a sparse decomposition, and only the check reveals it.

Code: \url{https://github.com/aisilab/spd-circuitry}\end{abstract}

\section{Introduction}

Mechanistic interpretability seeks to reverse-engineer neural networks into
human-interpretable mechanisms. Much work has been done in activation space, such as identifying directions in the model's residual stream~\citep{zou2023representation}, disentangling activations into underlying factors of variation through sparse autoencoders~\cite{sparseautoencodershighlyinterpretable,bricken2023monosemanticity}, or identifying causally relevant subgraphs of the computational graph~\citep{olah2020zoomin,marks2025sparsefeaturecircuitsdiscovering}. 
However, circuit discovery struggles to deal with redundancy in the models~\cite{meloux2025everything}, and sparse autoencoders suffer from feature splitting~\cite{absorptionstudyingfeaturesplitting,sparseautoencoderscanonicalunits,mendel2024sae}.

Parameter decomposition methods \citep{AttributionBasedParameterDecomposition,stochasticparameterdecomposition} take a different approach and operate primarily on the weights of the model: they factorize a trained network's parameters into components that are incentivized to (i) sum to the original model weights, (ii) be individually simple, and (iii) be sparsely used, so that each one may be considered as a separate mechanism.

Attribution-based Parameter Decomposition~\citep[APD;][]{AttributionBasedParameterDecomposition} uses full-sized components and gradient-based attribution to select the top-$m$ components responsible
for an input, but scales poorly as each component requires the same memory as the original model, and its top-$m$ attribution is sensitive to the choice of $m$, which must be fixed in advance.
Stochastic Parameter Decomposition
\citep[SPD;][]{stochasticparameterdecomposition} addresses this by constraining subcomponents to rank
one and through a learned importance function per component, at the cost of
requiring post-hoc clustering to recover higher-rank mechanisms.
These importance functions, trained to predict when the component must be active to faithfully reconstruct the behavior of the entire model, carry the key interpretability claim: a
sparse, near one-hot assignment is read as evidence that a subcomponent \emph{owns} a mechanism.

This claim is, however, not fully supported.
The stochastic-masking objective does tie the importance values to behaviour: ablating subcomponents marked unimportant leaves the output unchanged. But this does not constrain what retained subcomponents \emph{encode}. A subcomponent may be uniquely important for an input while the weights processing that input remain spread across many others, and inspecting the importance values does not reveal the difference.
For example, a model computing the volume of a cube can be decomposed into one subcomponent per side length: exposing structure but leaving the grouping implicit, or into a single volume subcomponent that captures the mechanism but not its parts. Which one a method recovers is decided by its objective and by subcomponent capacity: if a computation is determined by no single direction in a layer's activations, rank-one subcomponents must either distribute it or approximate it at the cost of reconstruction.

We propose
to close the gap by reading the decomposition's own weights: what each subcomponent reads
from the input, what it writes to the output, and which downstream subcomponents it
routes into. Comparing this routing against the importance assignment turns a sparsity
claim into a testable one. As a by-product the routing term supplies exactly the
cross-layer links that SPD does not represent and defers to post-hoc clustering.

We then ask whether the sparsity signal can be trusted, and construct a case where it cannot. We replace SPD's per-subcomponent importance function with a \emph{relational} one: a transformer block over subcomponents, with a Softmax and an entropy penalty, intended to group multi-dimensional features during training rather than by post-hoc clustering. Its assignment is markedly sparser than SPD's, yet the subcomponents it selects remain distributed across features. The sparsity is satisfied inside the importance head, without the parameters reorganizing to match. The routing-consistency check detects this, whereas importance values alone do not.
\noindent The main contributions of this work are:
\begin{itemize}

\setlength\itemsep{0.15em}

    \item We introduce the \textbf{importance--routing consistency check}
    (\S\ref{sub:consistency-check}), a diagnostic that verifies a decomposition's causal
    importance assignment against its learned weights, via what each subcomponent reads
    from the input ($\rho$), writes to the output, and routes into subcomponents of the
    next layer ($\Psi$). The routing term needs only the weights, and makes explicit the
    cross-layer structure that rank-one decompositions leave implicit.
    
    \item We introduce the \textbf{Toy Model of Geometry}
    (\S\ref{sec:tmg}), in which a network computes the volume of $n$-simplices from
    their vertices.
    No one-dimensional projection of the vertex coordinates determines the
    volume, so rank-one subcomponents are insufficient by construction. We contrast it with
    paired (dependent) Toy Model of Superposition (TMS; \S\ref{sec:tms-dependent}), where nominally two-dimensional inputs are \emph{collapsed} by the target model onto one hidden
    direction, and rank one suffices after all.

   \item
    We \textbf{generalize SPD to rank $k$ subcomponents and sweep the rank}, which
    Geometry makes testable. The extension produces the
    opposite of its intended effect: rather than one subcomponent absorbing an entire
    simplex, the added capacity is spent sharing features across fewer subcomponents.

    \item Using the check across SPD and two variants, we show that \textbf{sparse causal
    importance does not entail a sparse decomposition}: the relational 
    variant produces near one-hot assignments over subcomponents whose representation
    stays distributed, while SPD at its best setting shows importance and routing in
    agreement: a positive control that the check is not vacuous. Restoring SPD's sigmoid
    inside the relational architecture recovers the lost alignment (MMCS $0.999$ vs.\
    $0.824$ on $\mathrm{TMS}_{40\text{-}10}$), locating the cause in the normalized
    objective.
    
\end{itemize}

\section{Background}
\label{sec:background}
\label{sec:irreducibility}

A widespread view in mechanistic interpretability is the superposition hypothesis
\citep{elhage2022toymodelssuperposition}, which holds that a layer can carry more features than it has dimensions.
Relatedly, the linear representation hypothesis states that
high-level concepts are encoded as directions in a network's representation space
\citep{park2024linearrepresentationhypothesisgeometry}. 

Recent work separates a weak form
of this claim -- that \textit{some} features are linear -- from a strong form that
\textit{all} are \citep{mendel2024sae,smith2024strong}, and reports counterexamples: position encoded by magnitude in recurrent networks
\citep{csordás2024recurrentneuralnetworkslearn}, and days of the week
\citep{engels2025languagemodelfeaturesonedimensionally} or modular arithmetic
\citep{nanda2023progressmeasuresgrokkingmechanistic} in irreducible low-dimensional
subspaces.

The accompanying notion of \emph{reducibility}: when a feature splits into independent or mutually exclusive parts, is given in Appendix~\ref{app:reducibility}.
This criterion alone will not separate the two multi-dimensional settings we study, since in both a group's coordinates are gated on and off together. What separates them is whether the target function \emph{forces} more than one dimension: a simplex's volume is determined by no one-dimensional projection of its coordinates, whereas a co-occurring pair of TMS inputs can still be collapsed onto a single direction by the trained model (\S\ref{sec:tms-dependent}, \S\ref{sec:tmg}).

\section{Method}
\label{sec:method}

\subsection{Preliminaries}
\label{sec:spd_background}
SPD \citep{stochasticparameterdecomposition} decomposes a network's parameters into
components that are trained to be faithful to the original weights, minimal in the number needed per
input, and individually simple. Each weight matrix $W^l$ is decomposed into $C$ rank-one
subcomponents, whose sum is incentivized through a loss term to reconstruct $W^l$:
\begin{equation*}
W^{l}_{i,j} \approx \sum_{c=1}^{C} U^{l}_{i,c} V^{l}_{c,j},
\quad U^l \in \mathbb{R}^{d_{\text{out}} \times C}, \, V^l \in \mathbb{R}^{C \times d_{\text{in}}}
\end{equation*}
where $l$ indexes the layer and $c$ the subcomponent. The number of subcomponents $C$
is a hyperparameter independent of their rank (\S\ref{sub:methods:rankk}), and may
exceed $d_{\text{in}}$ and $d_{\text{out}}$, letting the method learn features in
superposition.

Three properties are
enforced by four jointly optimized terms. \emph{Faithfulness} is the mean squared error
between $W^l$ and the sum of its subcomponents,
\begin{equation}
    \mathcal{L}_{\text{faith}}
      = \frac{1}{N} \sum_{l=1}^{L} \sum_{i,j}
        \Bigl( W^{l}_{i,j} - \sum_{c=1}^{C} U^{l}_{i,c} V^{l}_{c,j} \Bigr)^{2},
    \label{eq:spd-faith}
\end{equation}
where $N$ is the total number of parameters of the target model.
\emph{Simplicity} follows from the rank-one constraint on the subcomponents, and
\emph{minimality} from stochastic masking: a subcomponent not needed for an input can be
sampled towards zero without changing the output. The purpose of the causal importance function
$\Gamma: \mathcal{X} \to [0,1]^{C \times L}$ is to determine whether a component must be active for keeping the model output unchanged. In SPD, it is a set of independent MLPs
$\gamma^l_c$.
\begin{equation}
g^{l}_{c}(x) = \sigma_{H}(\gamma^{l}_{c}(h^{l}_{c}(x))), \quad h^{l}_{c}(x) = \vec{V}_{c}^{l\top} \vec{a}^l(x)
\label{eq:spd-importance}
\end{equation}
with $\sigma_{H}$ a hard sigmoid,\footnote{$\sigma_{H}(x) = \min(\max(x,0),1)$.
\citet{stochasticparameterdecomposition} replace its flat regions with slope $0.01$ to avoid
dead gradients, using the lower-leaky variant in the reconstruction losses and the upper-leaky
variant in the minimality loss.} $\vec{a}^l(x)$ the layer activation, and
$h^l_c$ the scalar subcomponent $c$ reads from it.
With $r^l_c \sim \mathcal{U}(0,1)$, each subcomponent receives a mask
$m^l_c = g^l_c + (1-g^l_c)\,r^l_c$. Applying these masks to the subcomponents of $W^l$ gives
the masked weight matrix
\begin{equation}
    W'^{l}_{i,j} = \sum_{c=1}^{C} U^l_{i,c}\, m^l_c\, V^l_{c,j}.
\end{equation}
These are trained to reproduce the original output under a global
and a layer-wise reconstruction loss. In both, the deviation from this output is measured by a task-specific
divergence $D$, for which \citet{stochasticparameterdecomposition} use the KL divergence for
language models and the mean squared error otherwise; we use the mean squared error throughout.
The global loss masks all layers simultaneously, and the divergence is averaged over $S$ sampled masks:
\begin{equation}
    \mathcal{L}_{\text{rec}}
      = \tfrac{1}{S} \sum_{s=1}^{S} D\bigl(f(x \mid W'(x, r^{(s)})),\, f(x \mid W)\bigr).
    \label{eq:spd-rec}
\end{equation}
The layer-wise loss $\mathcal{L}_{\text{rec-l}}$ instead masks a single layer at a time, keeping
the original weights in all others, and averages over both the $L$ layers and the $S$ mask
samples. Minimality is incentivized by
\begin{equation}
    \mathcal{L}_{\text{min}}
      = \sum_{l=1}^{L} \sum_{c=1}^{C} \bigl|g^{l}_{c}(x)\bigr|^{p},
      \qquad p > 0,
      \label{eq:spd_minimality}
\end{equation}
and the full objective is
$\mathcal{L}_{\text{SPD}} = \mathcal{L}_{\text{faith}} + \beta_{1} \mathcal{L}_{\text{rec}} + \beta_{2} \mathcal{L}_{\text{rec-l}} + \beta_{3} \mathcal{L}_{\text{min}}$.

\subsection{Toy Model of Geometry}
\label{sec:tmg}

In all commonly used toy models, rank-one subcomponents are sufficient to express the ground-truth mechanisms. Language-model features, however, are not always encoded along a single direction (\S\ref{sec:background}). We therefore introduce the \emph{Toy Model of Geometry}, a setting in which rank one is insufficient by construction. Generalizing the cube example of
the introduction, a model computes the volume of an $n$-dimensional simplex from
its $n+1$ vertices in $\mathbb{R}^n$,
\begin{equation*}
    \mathrm{Vol}(v_1, \ldots, v_{n+1}) = \tfrac{1}{n!}\,\bigl|\det M\bigr|,
\end{equation*}
where $M = [\,v_2 - v_1,\ \ldots,\ v_{n+1} - v_1\,] \in \mathbb{R}^{n \times n}$.
For triangles in $\mathbb{R}^2$ the volume is a quadratic form in the six vertex coordinates whose rank exceeds one, so it is not constant on the level sets of any single linear functional of them: no one-dimensional projection of a simplex's coordinates determines its volume. A rank-one subcomponent reads exactly one direction from the layer input ($h^l_c = {V^l_c}^{\top} \vec{a}^l$, Eq.~\ref{eq:spd-importance}), and consequently cannot carry a whole simplex. Unlike the paired feature of \S\ref{sec:tms-dependent}, this setting cannot be satisfied by a collapse onto one direction.

The model receives $K$ simplices, each sampled with probability $p$ and otherwise zeroed
across all its coordinates. The architecture is a
single ReLU hidden layer matching Eq.~\ref{eq:irc-arch}, with
$W_{\text{in}} \in \mathbb{R}^{d_{\text{hidden}} \times K n(n+1)}$ and $W_{\text{out}} \in \mathbb{R}^{K \times d_{\text{hidden}}}$, where $n(n+1)$ is the number of
coordinates of a simplex in $\mathbb{R}^n$. Concretely, the simplices are triangles in
$\mathbb{R}^2$, with $K = 3$ and $d_{\text{hidden}} = 150$. The feature groups
$\{\mathcal{C}_g\}_{g=1}^{N_g}$ (here $N_g = K$) of \S\ref{sub:consistency-check} are the coordinate indices
of each simplex. Unlike TMS, $d_{\text{hidden}}$ far exceeds the input dimension
($d_{\text{in}} = 18$), so the model need not use superposition and should assign each
simplex a distinct subset of neurons.

\subsection{Importance--routing consistency}
\label{sub:consistency-check}
The importance function in SPD indicates \emph{which} subcomponents are active for an input, not
\emph{what} they compute. A decomposition may therefore assign importance sparsely while
the subcomponents it selects remain distributed across features. We detect this by reading
the learned weights: what each subcomponent reads, writes, and routes into.

\paragraph{Setting.}
We consider target models of the form
\begin{equation}
  f(x) = W_{\text{out}}\,\mathrm{ReLU}(W_{\text{in}}\,x),
  \label{eq:irc-arch}
\end{equation}
with $W_{\text{in}} \in \mathbb{R}^{d_{\text{hidden}} \times d_{\text{in}}}$ and
$W_{\text{out}} \in \mathbb{R}^{d_{\text{out}} \times d_{\text{hidden}}}$, whose input
coordinates admit a partition into ground-truth feature groups
$\{\mathcal{C}_g\}_{g=1}^{N_g}$, instantiated per experiment in \S\ref{sec:experiments}.

\paragraph{Reads and writes.}
The influence of group $g$ on hidden neuron $i$ is the total weight from that group's
columns into the neuron. In the target model this fixes the ground-truth routing,
$\rho_{[i,g]} := \sum_{j \in \mathcal{C}_g} W_{\text{in},[i,j]}$; over the decomposition
the same quantity gives group $g$'s contribution to neuron $i$ through subcomponent $c$,
\begin{equation}
  \rho_{c,[i,g]} := \sum_{j \in \mathcal{C}_g} W_{\text{in},c,[i,j]},
  \qquad
  \rho_{[i,g]} \approx \sum_{c=1}^{C} \rho_{c,[i,g]} ,
  \label{eq:irc-rho}
\end{equation}
so the second asks whether the decomposition reproduces what the first establishes. On the
output side, subcomponent $c$'s contribution at neuron $i$ to output $o$ is
$W_{\text{out},c,[o,i]}$.

\paragraph{Composition.}
The first- and second-layer subcomponents  interact through every hidden neuron they share, so we measure their total coupling: the
inner product, over neurons, of the input read by $c$ and the output written by $c'$,
\begin{equation}
    \Psi_{c',c} := \sum_{i=1}^{d_{\text{hidden}}}
    \Bigl( \sum_{j}  W_{\text{in},c,[i,j]}  \Bigr)
    \Bigl( \sum_{o} W_{\text{out},c',[o,i]} \Bigr).
    \label{eq:irc-psi}
\end{equation}
$\Psi_{c',c}$ is large when the neurons $c$ writes to are those $c'$ reads from. It follows
from composing the two subcomponents as one linear map, and is thus exact up to the ReLU.

\paragraph{Reading the check.}
Together these describe the routing through the decomposition, to be compared against the
importance values. The main criterion here is agreement (not modularity): where the ground-truth
computation is itself distributed, as in Compressed Computation (\S\ref{sec:tcc}), a
correct decomposition should show many subcomponents reading each input \emph{and} an
importance assignment that marks many of them important,
and one-to-one routing would be the wrong answer. In
the modular settings here, agreement does take the one-to-one form, and we observe it for
SPD at $\beta_3 = 10^{-5}$ (our positive control). Disagreement, a near
one-hot assignment over a distributed $\rho_{c,[i,g]}$, or many subcomponents funnelling
through one column of $\Psi$, indicates that the sparsity belongs to the importance
function rather than to the parameters.

\paragraph{Scope.}
The read and write quantities apply to any decomposed weight matrix. $\Psi$ is defined for any adjacent pair of distinct decomposed weight matrices.
However, since the toy model of superposition is an autoencoder with tied weights (\S\ref{sec:tms-independent}), the consistency check does not apply there. For the Toy Model of Compressed
Computation, whose residual architecture does not match Eq.~\ref{eq:irc-arch}, we employ a
neuron-level variant (Appendix~\ref{sec:tcc-experiment}). 

\subsection{Rank-$k$ subcomponents}\label{sub:methods:rankk}
A rank-one subcomponent cannot represent a feature spanning more than one direction, forcing it to be split across subcomponents or approximated
at the cost of reconstruction. To capture such features during training, the outer product
of two vectors becomes a product of two matrices,
\begin{equation}
W^{l}_{i,j} \approx \sum_{c=1}^{C} \sum_{s=1}^{k} U^{l}_{c,i,s} V^{l}_{c,s,j},
\label{eq:rank-k}
\end{equation}
with $U^l \in \mathbb{R}^{C \times d_{\text{out}} \times k}$ and
$V^l \in \mathbb{R}^{C \times k \times d_{\text{in}}}$. Each subcomponent
$W^{l}_{c}$ then has rank at most $k$, recovering SPD at $k=1$, while $k$ upper-bounds each subcomponent's representational capacity.

In SPD each subcomponent's importance is computed independently
(Eq.~\ref{eq:spd-importance}), so several subcomponents may be active for one input and
distribute a feature across them. The minimality loss (Eq.~\ref{eq:spd_minimality}) does
not correct this at rank $k$. It penalizes neither spreading a feature across
subcomponents nor a subcomponent encoding parts of several, which motivates our relational parameter decomposition approach introduced in the next section.

\subsection{Relational Parameter Decomposition}\label{sec:variant-space}
We therefore compare SPD against modifications along two axes: the \emph{architecture} of the causal
importance function (independent MLPs vs.\ a relational transformer block over
subcomponents) and its \emph{activation} (sigmoid vs.\ Softmax with an entropy penalty).
Orthogonally to these variants, we sweep the subcomponent \emph{rank} $k$ (\S\ref{sub:methods:rankk}). Ablating these axes lets us attribute what we observe to a
specific design choice.
SPD scores each subcomponent in isolation, so nothing prevents several of them from being
important for the same input. We therefore make importance \emph{relational}---normalized
across a layer's subcomponents and conditioned on all of their reads.
Stacking the reads $h^l_c(x) = V_c^{l\top}\vec{a}^l(x) \in \mathbb{R}^k$ into
$H^l(x) \in \mathbb{R}^{C \times k}$,
\begin{equation}
    g^l_{c}(x) = \mathrm{softmax}_c\bigl(\phi^l(H^l(x))\bigr),
    \label{eq:relational}
\end{equation}
where $\phi^l$ maps the $C$ reads to one scalar each. Read as a distribution, $g^l_c(x)$
expresses which subcomponent is held responsible for the layer's computation on $x$. We
instantiate $\phi^l$ as a standard transformer block \citep{vaswani2017attentionneed} with
a single attention head and no positional encoding, since subcomponents are exchangeable
(Appendix~\ref{sec:hyperparams}). The variant space we consider for our experiments consists of:

\paragraph{SPD.} \citet{stochasticparameterdecomposition} use independent MLPs with a sigmoid and Eq.~\ref{eq:spd_minimality}'s minimality loss.
\paragraph{Relational SPD (RSPD).} The transformer importance function with a Softmax, so
$\sum_{c} g^l_c(x) = 1$. At $p=1$ this makes Eq.~\ref{eq:spd_minimality} degenerate,
each layer contributing a constant; at $p<1$ it is minimized exactly at one-hot
assignments. We state the pressure toward concentration directly, as assignment entropy, differentiable through the simplex interior:
\begin{equation}
    \mathcal{L}_{\text{min}} = - \frac{1}{L} \sum_{l=1}^{L} \sum_{c=1}^{C} g^l_c(x) \log g^l_c(x)
    \label{eq:entropy-minimality}
\end{equation}
    
\paragraph{SPD\,+\,attention.} The transformer importance function with SPD's
sigmoid activation on the importance functions and the original minimality loss.

\section{Results}
\label{sec:experiments}
We study four toy models, summarized in Table~\ref{tbl:Experiment_overview}. 

\begin{table*}[t]
\centering
\footnotesize
\setlength{\tabcolsep}{6pt}
\begin{tabular}{lcccc}
\toprule
& \textbf{TMS} & \textbf{Dependent TMS} & \textbf{Compressed Comp.} & \textbf{Geometry} \\
\midrule
Objective & $x \mapsto x$ & $x \mapsto x$ & $x \mapsto x + \mathrm{ReLU}(x)$ & $x \mapsto \mathrm{Vol}(x)$ \\
\midrule
Statistical dependence & $\times$ & $\checkmark$ & $\times$ & $\checkmark$ \\
Input coords.\ per group & $1$ & $2$ & $1$ & $6$ \\
Learned group repr. & 1-D & 1-D (collapsed) & Distributed & Multi-D \\
Rank one sufficient & $\checkmark$ & $\checkmark$ & $\checkmark$ & $\times$ \\
Ground truth & One-hot & One-hot per pair & Distributed & One-hot per simplex \\
\bottomrule
\end{tabular}
\caption{Overview of toy models. Objectives are elementwise over
$x \in \mathbb{R}^{d_{\text{in}}}$. Geometry uses triangles in $\mathbb{R}^2$. Both
Dependent TMS and Geometry have co-occurring groups, but the trained model collapses each
TMS pair onto one direction, whereas a simplex's volume is determined by no
one-dimensional projection of its coordinates (\S\ref{sec:background}).}
\label{tbl:Experiment_overview}
\end{table*}

\subsection{Toy Models of Superposition (TMS)}
\label{sec:tms-independent}
TMS \citep{elhage2022toymodelssuperposition} reconstructs sparse vectors through a
lower-dimensional bottleneck, forcing features into superposition: a single-hidden-layer
autoencoder with tied weights, $\hat{x} = \mathrm{ReLU}(W^{\top}Wx + b)$, with
$W \in \mathbb{R}^{d_{\text{hidden}} \times d_{\text{in}}}$ and
$d_{\text{in}} \gg d_{\text{hidden}}$. We study two regimes: independent and paired inputs, holding subcomponent rank at $1$, which is the ground-truth structure and isolates the effect of the importance function.

\paragraph{Metrics.}
We report mean max cosine similarity (MMCS) \citep{cunningham2023takingfeatures}, the mean
over target columns of the cosine to the best-aligned subcomponent, and the mean $L_2$
ratio (ML2R) \citep{stochasticparameterdecomposition}, the mean ratio of that
subcomponent's norm to the target column's. $\text{MMCS}=1$ is perfect directional
recovery; ML2R below $1$ indicates shrinkage
\citep{jermyn2024tanhPenaltyDictionaryLearning,AttributionBasedParameterDecomposition} and
above $1$ excess magnitude, so $|\text{ML2R}-1|$ is the quantity of interest. Both are
defined in Appendix~\ref{app:metrics}.

\paragraph{Independent inputs.}
\label{sec:tms-indep-regime}
With $x_j \sim \mathcal{U}(0,1)$, the ground-truth decomposition is $d_{\text{in}}$
rank-one matrices, each non-zero along one column. Following
\citet{stochasticparameterdecomposition} we train $\mathrm{TMS}_{5\text{-}2}$ and
$\mathrm{TMS}_{40\text{-}10}$ ($d_{\text{in}}$-$d_{\text{hidden}}$). SPD recovers the target geometry almost exactly
(Table~\ref{tab:tms_results}): $\text{MMCS} = 1.00$ on both, $\text{ML2R}$ at or
just above $1$. RSPD reaches near-zero losses but neither aligns its subcomponents nor
concentrates full magnitude in one, giving lower ML2R with high variance. It does concentrate magnitude on the right \emph{number} of subcomponents
(Figure~\ref{fig:tms_5_2}) and its importance values match SPD's on
$\mathrm{TMS}_{5\text{-}2}$, both assigning one subcomponent per input. This is the dissociation in its simplest form: identical importance assignments, different underlying
geometry, visible here only because the ground truth is known, which is what the check of
\S\ref{sub:consistency-check} substitutes for when it is not. The intermediate variant
separates the two changes: SPD\,+\,attention recovers MMCS almost fully on
$\mathrm{TMS}_{40\text{-}10}$ ($0.999$ vs.\ RSPD's $0.824$), so the transformer importance
function is not what breaks the decomposition.

\paragraph{Paired inputs.}
\label{sec:tms-dependent}
To introduce statistical dependence, we partition the $40$ inputs into $20$
pairs, each jointly inactive with probability $1-p$ and otherwise drawn independently from
$\mathcal{U}(\epsilon,1)$: members co-occur while their magnitudes stay independent.
The trained model collapses them anyway, aligning both members along one direction
(within-group cosine $0.999 \pm 0.010$ vs.\ $0.053 \pm 0.223$ across groups), so a single rank-one subcomponent suffices (Table~\ref{tab:tms-paired-cosine-similarity}).
Two things follow: what a rank-one subcomponent captures is set by the target model's
learned geometry rather than the nominal input dimension, and TMS cannot test the rank-$k$
extension at all, which motivates \S\ref{sec:tmg}. Both methods assign one subcomponent per
pair, RSPD to distinct subcomponents and SPD to overlapping ones
(Figure~\ref{fig:both}); both reach perfect MMCS, and despite the overlap SPD
achieves the better ML2R (Table~\ref{tab:tms_results}). The intermediate variant is the strongest ($\text{MMCS}=0.9997$, $\text{ML2R}=1.035 \pm 0.001$) at far lower
variance than SPD: the relational architecture with a sigmoid \emph{helps} here, further implicating the Softmax--entropy objective.

\subsection{Toy Model of Compressed Computation}
\label{sec:tcc}
The Toy Model of Compressed Computation approximates $100$ ReLU functions,
$y_i = x_i + \mathrm{ReLU}(x_i)$, through a $50$-dimensional bottleneck, forcing the
model to learn an approximation rather than an exact reconstruction
\citep{bhagat2025compressed}. Here the ground truth is \emph{distributed}: the
computation cannot be attributed to single directions in superposition, and aligns more
closely with the basis vectors of the hidden space
\citep{bhagat2025compressed,stochasticparameterdecomposition}. 
This separates our criterion from a preference for modularity: the correct decomposition here is a dense funnel, so a check rewarding one-to-one routing would reject it. Under the neuron-level variant, RSPD's one-hot assignment nonetheless suggests a monosemantic decomposition, while no single subcomponent captures the target model's full neuron contribution---the same disagreement seen elsewhere, in a setting where density is not itself the fault. 
Full figures are given in Appendix~\ref{sec:tcc-experiment}.

\subsection{Results on the Toy Model of Geometry}\label{sub:results:tmg}

\paragraph{Target model structure.}
Applying the target-level diagnostic (Eq.~\ref{eq:irc-rho}), the trained network is
predominantly modular (Appendix Figure~\ref{fig:simplex_target_structure}): each simplex activates
a distinct subset of hidden neurons, and those neurons feed that simplex's output.
Folding these into a group-to-output matrix gives an almost diagonal structure (Appendix Figure~\ref{fig:simplex_group_output}). The ground-truth decomposition of the first
layer should therefore be a set of subcomponents each causally important for exactly one simplex, with the second layer likewise assigning each simplex its own neurons rather than a shared set. Whether a decomposition recovers this depends on two factors, which we vary one at a time: how much each subcomponent may represent, and how strongly minimality penalizes spreading importance.

\begin{figure}[t]
    \centering
    \begin{subfigure}{\columnwidth}
        \centering
        \includegraphics[width=0.82\columnwidth]{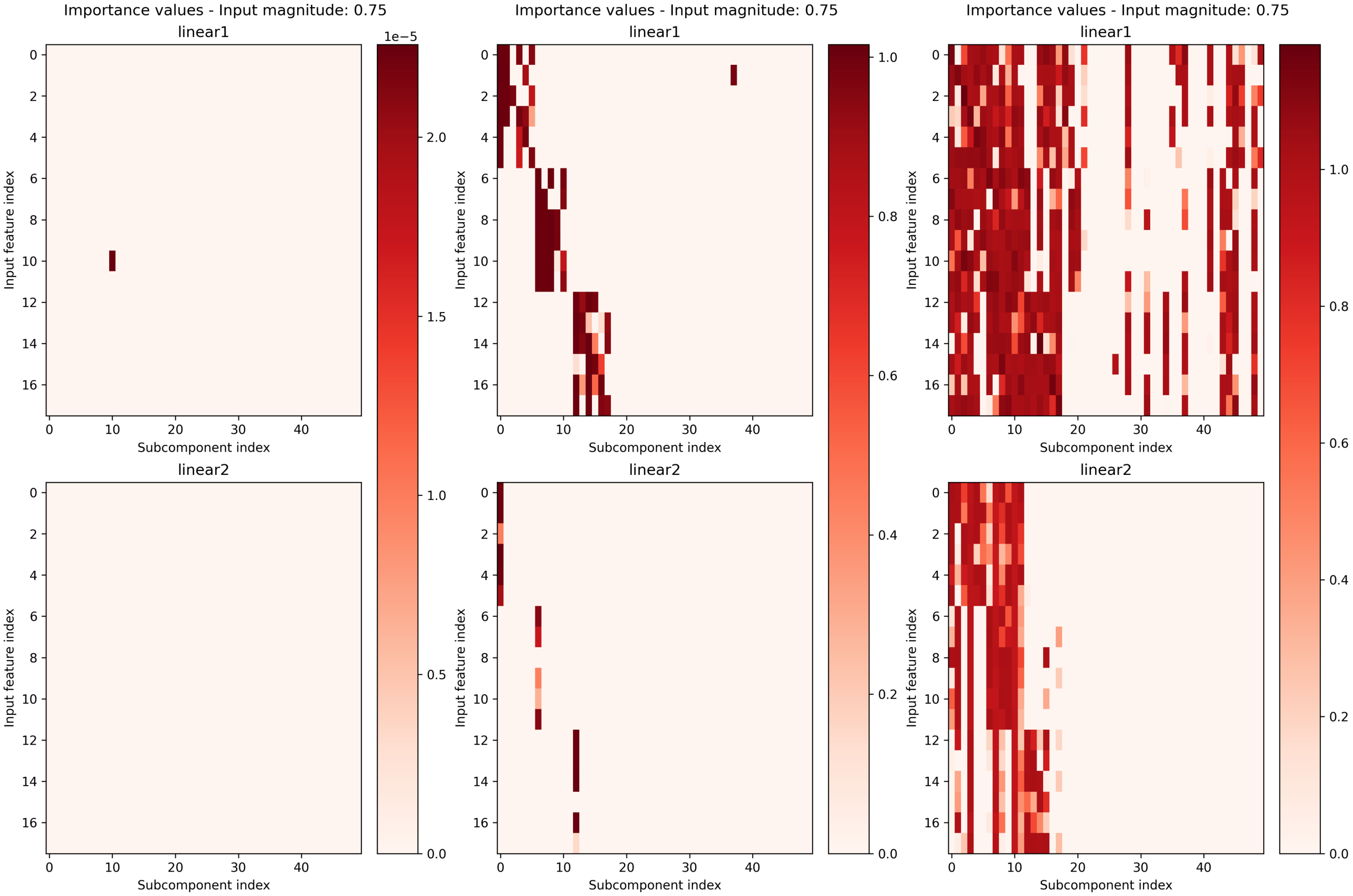}
        \caption{SPD}
        \label{fig:min_spd}
    \end{subfigure}
    \\[0.4em]
    \begin{subfigure}{\columnwidth}
        \centering
        \includegraphics[width=0.82\columnwidth]{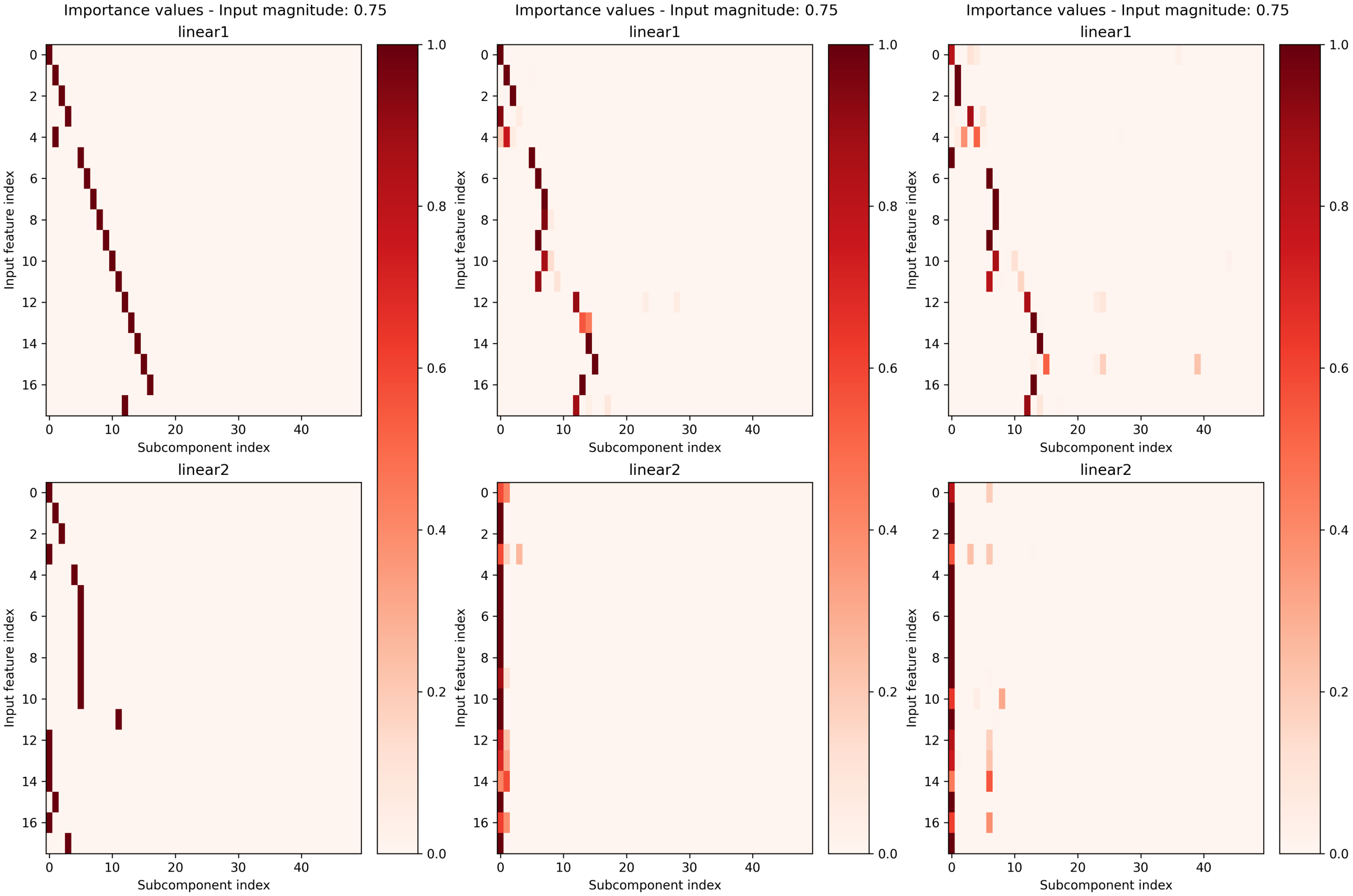}
        \caption{RSPD}
        \label{fig:min_rspd}
    \end{subfigure}
    \caption{Causal importance across the minimality sweep, each input activated in
    isolation at magnitude $0.75$. Panels give $\beta_3 \in [10^{-3}, 10^{-5}, 10^{-6}]$ at
    rank one; within each, the upper heatmap is $W_1$ and the lower $W_2$, rows indexing
    subcomponents and columns the importance value, permuted per panel. RSPD is markedly
    sparser at $10^{-3}$, which
    Figure~\ref{fig:softmax_spd_minimality_sweep_condensed} shows is not reflected in the
    routing. Full sweeps in Appendix~\ref{app:figures}.}
    \label{fig:minimality_sweeps}
\end{figure}

\paragraph{Varying the minimality coefficient.}
With rank fixed at $k$=1, we vary $\beta_3$ to compare how the methods allocate
importance when a rank-one subcomponent cannot represent a simplex. SPD's structure is clearest at $10^{-5}$, where each simplex's coordinates
become important for a distinct block of subcomponents, reproducing the hypothesized
ground truth at the simplex level, though within a group, importance over
coordinates remains spread across several subcomponents. Either side of
this value the decomposition degrades: at $10^{-3}$ the minimality loss dominates and
almost all importance is suppressed, and at $10^{-6}$ the grouping dissolves, with
subcomponents becoming important for several simplices (Figure~\ref{fig:min_spd}).
RSPD is instead sparsest at $\beta_3 = 10^{-3}$, where each
subcomponent is causally important for a single coordinate of one simplex, and spreads
across coordinates of the same simplex as $\beta_3$ relaxes
(Figure~\ref{fig:min_rspd}). The second layers also diverge: SPD at $10^{-5}$ assigns
one subcomponent per simplex, whereas RSPD assigns a single subcomponent to all three.

\begin{table}[t]
\centering
\footnotesize
\setlength{\tabcolsep}{3pt}
\renewcommand{\arraystretch}{1.15}
\begin{tabular}{lccc}
\toprule
& SPD & \makecell{SPD\,+\\attention} & RSPD \\
\midrule
\multicolumn{4}{l}{\textit{$\mathrm{TMS}_{5\text{-}2}$, independent}} \\
MMCS  & $1.00$ & $0.969 \pm 0.028$ & $0.970 \pm 0.028$ \\
ML2R  & $1.00$ & $1.175 \pm 0.030$ & $0.829 \pm 0.130$ \\
\midrule
\multicolumn{4}{l}{\textit{$\mathrm{TMS}_{40\text{-}10}$, independent}} \\
MMCS  & $1.00$ & $0.999 \pm 0.002$ & $0.824 \pm 0.090$ \\
ML2R  & $1.055 \pm 0.045$ & $0.736 \pm 0.180$ & $0.566 \pm 0.489$ \\
\midrule
\multicolumn{4}{l}{\textit{$\mathrm{TMS}_{40\text{-}10}$, paired}} \\
MMCS  & $1.00$ & $0.9997$ & $1.00$ \\
ML2R  & $0.900 \pm 0.344$ & $1.035 \pm 0.001$ & $0.720 \pm 0.465$ \\
\bottomrule
\end{tabular}
\caption{Decomposition quality on TMS. SPD\,+\,attention is the intermediate variant
(transformer importance function, sigmoid activation). Reported
$\pm$ values are standard deviations across the $d_{\text{in}}$ input columns of a single
decomposition run (all runs use seed $67$); values below $0.001$ are omitted.}
\label{tab:tms_results}
\end{table}

\begin{figure*}[t]
    \centering
    \includegraphics[width=0.87\textwidth]{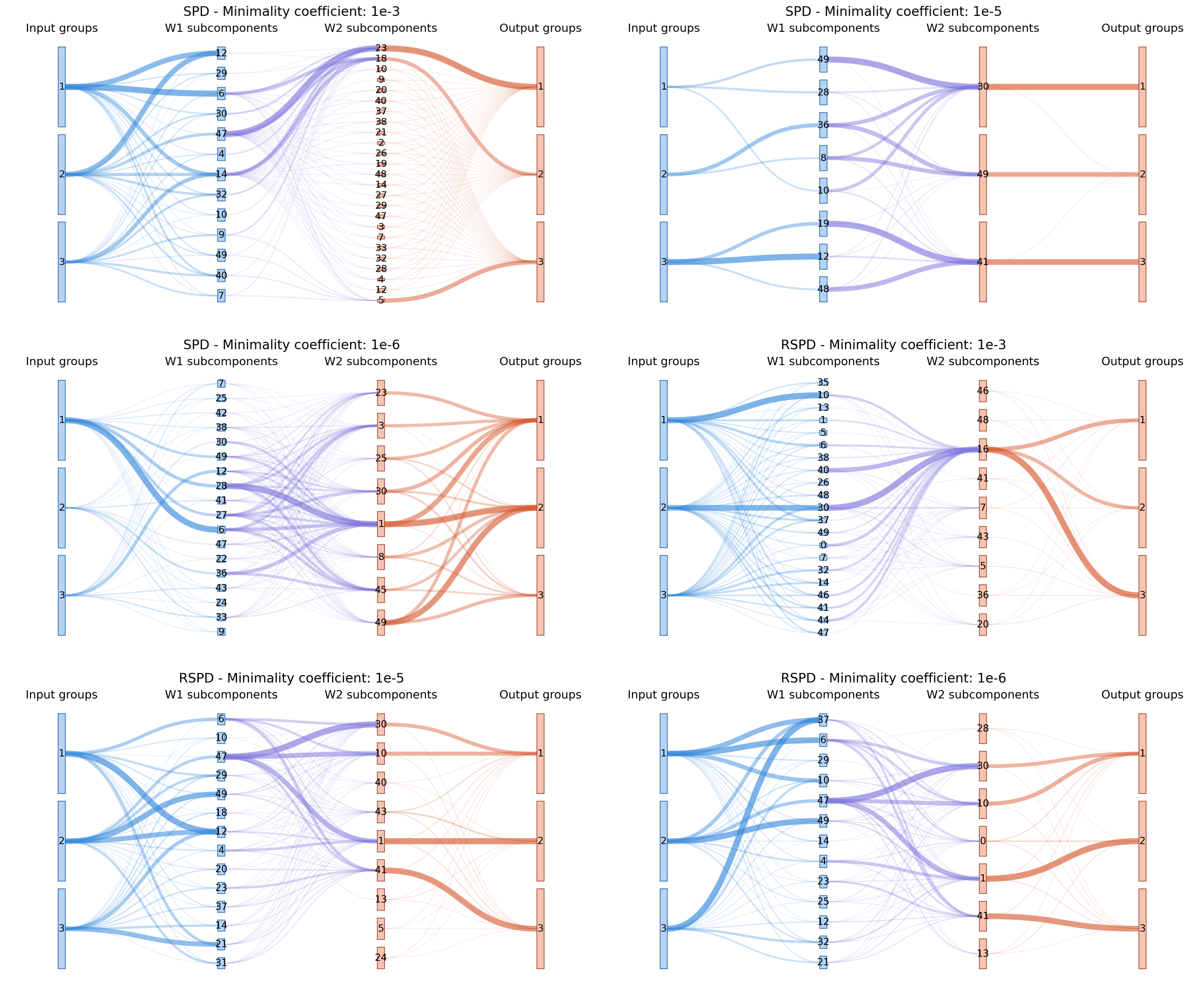}
    \caption{Importance--routing consistency check for SPD and RSPD, rank fixed at $k=1$
    and $\beta_3$ varied over $[10^{-3},10^{-5},10^{-6}]$ (left-to-right, row-major). Only
    subcomponents accounting for $80\%$ of the total $L_1$ norm in each layer are shown.
    Left edges give $\sum_{i} \rho_{c,[i,g]}$ (Eq.~\ref{eq:irc-rho}); middle edges the
    coupling matrix $\Psi_{c',c}$ (Eq.~\ref{eq:irc-psi}); right edges
    $\sum_{i} W_{\text{out},c,[o,i]}$. Edge widths are scaled to the largest edge in each
    edge set.}
    \label{fig:softmax_spd_minimality_sweep_condensed}
\end{figure*}

\paragraph{Consistency check: minimality.}
In SPD, routing is \emph{consistent} with the importance values. At $\beta_3 = 10^{-3}$
and $10^{-6}$ the subcomponents are largely unorganized, many important for multiple
simplices; at the intermediate $10^{-5}$ a small number route the majority of the signal in
an organized manner (Figure~\ref{fig:softmax_spd_minimality_sweep_condensed}). This is the
positive control of \S\ref{sub:consistency-check}: importance and routing agree.

In RSPD they \emph{disagree}. The near one-hot values predict that each input group
projects to a disjoint set of subcomponents, but the routing is far more distributed. The
main change as $\beta_3$ relaxes is in $\Psi$: at $\beta_3 = 10^{-3}$ every
subcomponent is coupled to a single second-layer subcomponent, and the coupling
gradually spreads across several. The sparsity in Figure~\ref{fig:min_rspd} is thus a property of the importance function, not of the decomposition.

\paragraph{Varying the rank.}
Increasing rank raises each subcomponent's capacity (\S\ref{sub:methods:rankk}), so a
higher-rank subcomponent could in principle absorb an entire simplex. To isolate capacity,
rank is swept with $\beta_3$ fixed at the value giving the clearest decomposition at $k=1$:
$10^{-5}$ for SPD, $10^{-3}$ for RSPD.

In SPD, the minimality loss does not consolidate each simplex into a single subcomponent.
Instead, as subcomponents become more expressive, fewer remain active and each becomes
causally important for multiple simplices in the first layer, while the second layer keeps
one subcomponent per simplex (Appendix Figure~\ref{appendix:SPD_rank_sweep}). RSPD's importance assignment does show the desired trend: as rank increases, one subcomponent
gradually becomes causally important for one simplex in the input layer, while the output
layer behaves as in the minimality sweep, with one subcomponent important for all three
simplices and the rest inactive (Appendix Figure~\ref{appendix:RSPD_rank_sweep}).

\paragraph{Consistency check: rank.}
This pattern does not translate into the underlying representation. Although RSPD's
importance values suggest one subcomponent takes monosemantic ownership of each simplex,
its $W_{\text{in}}$ subcomponents remain distributed; the effect of rank instead shows up in
$\Psi$, where all subcomponents route through a single $W_{\text{out}}$ subcomponent
carrying most of the layer's norm (Appendix Figures~\ref{fig:spd_rank_minimality_sweep}
and~\ref{appendix:RSPD_rank_io}). In
SPD, by contrast, routing follows the importance values: first-layer subcomponents grow more
entangled while the second layer is largely unchanged.

The rank-$k$ extension therefore produces the opposite of its intended effect: rather than letting one subcomponent absorb an entire
multi-dimensional
feature, the added capacity is spent
sharing several features across fewer subcomponents, entangling computations that should
remain separate.

\section{Discussion}\label{sec:discussion}

All 81 decompositions reproduce the target weights and outputs closely (median faithfulness loss below  $4 \cdot 10^{-5}$), yet SPD and RSPD produce very different internal structures. The central finding is that a sparse causal importance assignment does not entail a sparse underlying decomposition. The dissociation appears in all three settings, most starkly in TMS: there SPD and RSPD produce the \emph{same} importance assignment yet diverge in MMCS and ML2R, with RSPD recovering a rotated geometry. 

\paragraph{Cross-layer structure from the weights.} Constraining subcomponents to
rank one means a mechanism spanning several directions must be split across
subcomponents, and SPD recovers the grouping only by clustering them after
training. The coupling matrix $\Psi$ (Eq.~\ref{eq:irc-psi}) supplies this
structure directly, and unlike co-activation statistics it reflects what the
parameters compose rather than which subcomponents happen to fire together -- a
natural affinity matrix for exactly the clustering step SPD leaves open. Evaluating clustering based on 
$\Psi$ is left for future work.

\paragraph{The normalized objective, not the architecture.}
We had hypothesized that normalizing the importance distribution would tie it to each
subcomponent's magnitude, so that predicted importance and share of the reconstruction would
correlate. This did not hold. 
The intermediate variant localizes the cause:  restoring SPD's sigmoid inside the relational architecture preserves the directional alignment that RSPD loses, and on paired TMS gives the best magnitude recovery of the three variants (Table~\ref{tab:tms_results}). The relational architecture is therefore not what breaks the decomposition; the Softmax--entropy objective is.
Concurrent work likewise achieves good results with a transformer-based importance assignment \citep{bushnaq2026interpreting_new_spd}.

\paragraph{Beyond toy models.}
Recent work has shown that parameter
decomposition approaches are applicable to small transformers
\citep{christensen2025decompositionsmalltransformermodels} and to language-model parameters
\citep{bushnaq2026interpreting_new_spd}.
In such settings there is usually no ground truth, and importance sparsity is the main evidence available. A signal that the objective can produce on its own therefore needs a weight-level check before it is relied on, which is what the importance--routing consistency check provides.

Our routing-consistency check transfers to a transformer MLP block without modification: its input and output projections are an adjacent pair of distinct decomposed weight matrices, which is exactly what $\Psi$ (Eq.~\ref{eq:irc-psi}) requires, so the coupling between the subcomponents of the two projections can be computed from the weights alone. 
The read and write quantities (Eq.~\ref{eq:irc-rho}) transfer as well, but they are stated over a partition of the input coordinates into feature groups, which a language model does not come with; there they would have to be read against a hypothesised grouping, and $\Psi$ is the part that remains available without one. Attention, the residual stream, and composition across blocks are not covered by the present construction and would each need their own treatment.

Validation is the harder half. A diagnostic can only be checked where the correct decomposition is known independently, which is why this study is limited to toy settings with a known ground truth. The natural next validation setting is therefore transformers whose mechanism is known by construction, such as RASP programs \citep{weiss2021thinking} compiled with Tracr \citep{lindner2023tracr}, where recovered routing can be checked against a specified computation before the check is applied to models whose mechanisms are unknown.

\paragraph{Automating the check by scoring the reads.}
We read the check by inspection, which does not scale: automating it means
reducing the comparison to a scalar, and a scalar that needs no ground truth
would turn the check from a diagnostic into a model-selection criterion.
Our own attempt scored the agreement between the coupling that the importance
values imply and the coupling that the weights implement (Eq.~\ref{eq:irc-psi}),
and it failed to separate the positive control from the failure case. This is because in RSPD the second-layer importance also concentrates
on a single subcomponent, so importance and routing do agree at the coupling
level, and a score built on $\Psi$ alone reports that agreement correctly.
The disagreement sits one layer up, in the reads: near one-hot importance over
a $\rho_{c,[i,g]}$ (Eq.~\ref{eq:irc-rho}) that stays distributed. A read-side
score needs no ground-truth partition, because the importance assignment
supplies the grouping: for each subcomponent, take the inputs for which it is
marked important, and measure the share of its read mass falling on them
against the share a uniform read profile would give. Future work may investigate how this score responds to the
threshold that defines the group, and whether it leaves Compressed Computation
unpenalised, where a distributed read profile would be correct.

\paragraph{Relation to existing diagnostics.}
Our input- and output-side quantities are close relatives of the
neuron-contribution measure used by \citet{stochasticparameterdecomposition} to inspect
their compressed-computation decomposition: both attribute a subcomponent's weights to a
known set of input features, and both therefore presuppose that partition. The coupling
matrix $\Psi$ is the part that does not. \citet{stochasticparameterdecomposition} suggest computing causal importance
jointly across subcomponents rather than independently as a direction for future work, and
our RSPD is a direct instantiation of that suggestion. Concurrently, adVersarial Parameter
Decomposition \citep{bushnaq2026interpreting_new_spd} replaces SPD's stochastic masking
with an adversarial objective, and likewise reports collinear circuits collapsing into one
subcomponent, consistent with our finding that what a rank-one subcomponent captures is
set by the target model rather than by the constraint alone.

\section{Conclusion}
Parameter decomposition methods are largely evaluated by the sparsity of the causal
importance assignments they produce. We have shown that this signal can be manufactured by
the objective alone: a Softmax-normalized, entropy-penalized importance function yields
markedly sparser assignments than SPD while leaving its subcomponents distributed across
features. Detecting this requires checking the assignment against the weights, which is what
the importance--routing consistency check does; its coupling term additionally exposes the
cross-layer structure that rank-one decompositions leave to post-hoc clustering. Exhibiting the dissociation requires a target function with no one-dimensional solution, which the
Toy Model of Geometry supplies, and which also shows that raising subcomponent rank does not consolidate a multi-dimensional feature. Sparsity of importance
should be treated as a hypothesis about a decomposition, to be verified against the
parameters.

\section*{Limitations}

\paragraph{The check is read qualitatively.}
We compare routing against importance by inspection rather than by a scalar score. A score would allow decompositions to be ranked without ground truth, making the check a selection criterion rather than a diagnostic; we do not provide one. Our own attempt, scoring agreement between the coupling implied by the importance values and the coupling implemented by the weights, failed to separate the positive control from the failure case, because it compared the two couplings, and in RSPD importance and routing agree at that level. We provide our ideas for automatizing the check in \S\ref{sec:discussion}.

\paragraph{Scope of Importance--Routing Consistency.}
The coupling matrix $\Psi$ is defined for any pair of adjacent decomposed linear layers, but it requires distinct first- and
second-layer weights. It is therefore not applicable to the tied-weight TMS autoencoder, and
its extension to deeper networks, attention, and residual streams is not addressed here. The
input- and output-side quantities generalize more readily, but the check as a whole has been
validated only in settings with a known ground-truth decomposition.

\paragraph{An incomplete control.}
Compressed Computation is the one setting whose correct decomposition is distributed, making it the natural test of whether the check penalises legitimate
density rather than genuine disagreement. Only relational decompositions were trained for
it, so its result cannot be contrasted against an SPD baseline in the same setting; training
one would complete the control and is the first experiment we would add.

\paragraph{Irreducibility of the recovered subcomponents.}
We do not examine whether learned subcomponents are \emph{reducible}
(Eq.~\ref{eq:reducibility}). The definition applies to features under an input
distribution, not parameters, and its extension to subcomponents is unresolved; applying the criterion would also require searching over the
orthonormal $R$ and offset $v$ at every split $d_1$, which we do not provide. Adapting the
algorithms of \citet{engels2025languagemodelfeaturesonedimensionally}, or using the
conditions to split subcomponents containing collinear features
\citep{bushnaq2026interpreting_new_spd}, are natural next steps.

\paragraph{Computational cost.}
Computing relational importance via a transformer over subcomponents scales quadratically with
the number of subcomponents, whereas SPD scales linearly.

\paragraph{Scale and hyperparameter sensitivity.}
Every setting studied here is a toy model with a known ground-truth decomposition. The variants
have not been tested on larger models, where the true decomposition is unknown, and which is
ultimately where a parameter decomposition method must prove useful. This is compounded by a
strong sensitivity to hyperparameters, in particular the minimality coefficient and the
subcomponent rank, which were tuned against the known ground truth. 
Relatedly, the intermediate SPD\,+\,attention variant was evaluated on TMS but not on the Toy Model of Geometry, so the attribution of the dissociation to the normalized objective rests on the TMS ablation.
Each configuration was trained once; the reported spreads are across input columns
within a run, so run-to-run variance under different random seeds is not quantified.

\section*{Use of AI Assistants}
We used an AI assistant during the preparation of this manuscript, for
proofreading and copy-editing, for drafting the \LaTeX{} of the loss
definitions in \S\ref{sec:spd_background}, which we verified against
\citet{stochasticparameterdecomposition}, and for drafting the paragraph
``Automating the check by scoring the reads'' in \S\ref{sec:discussion},
whose proposed read-side score was formulated in discussion with the
assistant. All experiments, results, and analyses are our own, and we
verified all statements and references.

\section*{Acknowledgments}
This research was supported in part by the MIST project, funded by the Novo Nordisk Foundation under grant reference number NNF25OC0103204.

\bibliography{references}

\newpage
\appendix
\section{Model training}
\label{sec:hyperparams}

\subsection{Toy Model of Superposition}
Following \citet{stochasticparameterdecomposition}, the target models for both $\mathrm{TMS}_{5\text{-}2}$ and $\mathrm{TMS}_{40\text{-}10}$ were trained for 10{,}000 epochs with AdamW at a constant learning rate of $5 \times 10^{-3}$. 
Each feature was sampled to be active with probability $p = 0.05$, and when active, its coordinates were sampled uniformly from $[0,1]$
in the independent model. Similarly, in the paired
version, the features were sampled from $[0.1,1]$ with $p=0.05$ or both zero with probability $1-p$.

\textbf{Decomposition Hyperparameters:}
\renewcommand\labelitemi{\tiny$\bullet$}
\begin{itemize}
    \setlength\itemsep{0em}
    \item Optimizer: Adam, with a learning rate of $10^{-3}$, with a cosine learning rate schedule.
    \item Training duration: 40{,}000 steps, with a batch size of 4096
    \item Data distribution: Following the data distribution of the model.
    \item Transformer parameters: The importance transformer consisted of a single attention head, with a hidden dimension of 32, scaled by $4$ in the feedforward layer. 
    \item SPD coefficients: $\mathcal{L}_{\text{faithfulness}}=1$, $\mathcal{L}_{\text{Stochastic-recon}}=1$, $\mathcal{L}_{\text{Stochastic-recon-layerwise}}=1$, $\mathcal{L}_{\text{minimality}}$ was swept from $10^{-1}$ to $10^{-6}$ in steps of $10^{-1}$.
\end{itemize}

\subsection{Toy Model of Compressed Computation}

The target model training was also copied from \citet{stochasticparameterdecomposition},
with AdamW, a learning rate of $3 \times 10^{-3}$ scheduled through cosine decay
and weight decay of 0.01. Input was sampled from the interval $[-1,1]$ with a probability of $p = 0.01$ and zero with probability $1-p$.

\textbf{Decomposition Hyperparameters:}
\renewcommand\labelitemi{\tiny$\bullet$}
\begin{itemize}
    \setlength\itemsep{0em}
    \item Optimizer: Adam, with a learning rate of $2 \times 10^{-3}$ scheduled using cosine decay.
    \item Training duration: 40{,}000 steps, with a batch size of 4096
    \item Data distribution: Following the data distribution of the model.
    \item Transformer parameters: The importance transformer consisted of a single attention head, with a hidden dimension of 32, scaled by $4$ in the feedforward layer. 
    \item Loss coefficients: $\mathcal{L}_{\text{faithfulness}}=1$, $\mathcal{L}_{\text{Stochastic-recon}}=1$, $\mathcal{L}_{\text{Stochastic-recon-layerwise}}=1$, $\mathcal{L}_{\text{minimality}}$ was swept from $10^{-1}$ to $10^{-6}$ in steps of $10^{-1}$.
\end{itemize}

\subsection{Results of the Toy Model Compressed Computation}
\label{sec:tcc-experiment}

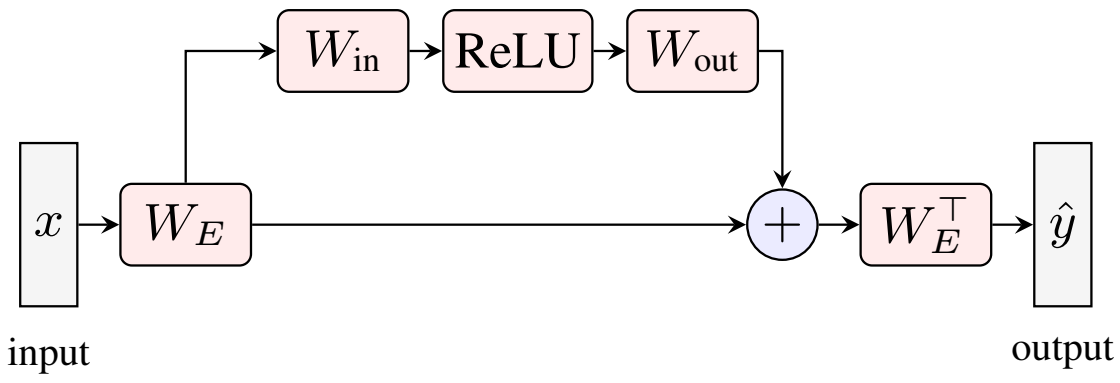
\begin{figure}[t]
\centering
\resizebox{\columnwidth}{!}{
\begin{tikzpicture}[
  box/.style={draw, rounded corners=2pt, minimum width=0.8cm, minimum height=0.5cm,
              inner sep=2pt, font=\footnotesize, fill=red!8},
  io/.style={draw, minimum width=0.35cm, minimum height=1.0cm,
             inner sep=1pt, font=\footnotesize, fill=black!4},
  op/.style={draw, circle, inner sep=1pt, font=\footnotesize, fill=blue!8},
  >=stealth]
  \node[io] (x) {$x$};
  \node[box, right=0.25cm of x] (we) {$W_E$};
  \node[box, above right=0.55cm and 0.15cm of we] (win) {$W_{\text{in}}$};
  \node[box, right=0.2cm of win] (relu) {ReLU};
  \node[box, right=0.2cm of relu] (wout) {$W_{\text{out}}$};
  \node[op] (plus) at ([xshift=0.55cm]wout |- we) {$+$};
  \node[box, right=0.25cm of plus] (wet) {$W_E^{\top}$};
  \node[io, right=0.25cm of wet] (y) {$\hat{y}$};
  \draw[->] (x) -- (we);
  \draw[->] (we) |- (win);
  \draw[->] (win) -- (relu);
  \draw[->] (relu) -- (wout);
  \draw[->] (wout) -| (plus);
  \draw[->] (we) -- (plus);
  \draw[->] (plus) -- (wet);
  \draw[->] (wet) -- (y);
  \node[below=0.05cm of x, font=\scriptsize] {input};
  \node[below=0.05cm of y, font=\scriptsize] {output};
\end{tikzpicture}}
\caption{Architecture of the Toy Model of Compressed Computation, trained with targets
$y = x + \mathrm{ReLU}(x)$. Redrawn after \citet{bhagat2025compressed}.}
\label{fig:cc-arch}
\end{figure}

The Toy Model of Compressed Computation, already studied by SPD
\citep{stochasticparameterdecomposition}, APD
\citep{AttributionBasedParameterDecomposition}, and more recently by
\citet{bhagat2025compressed}, is trained to compute the elementwise function
$y_i = x_i + \mathrm{ReLU}(x_i)$ through a residual MLP with a lower-dimensional
hidden representation (Figure~\ref{fig:cc-arch}).

The architecture consists of an embedding matrix $W_E$, an unembedding matrix
$W_U = W_E^\top$, and a residual MLP with input projection
$W_{\text{in}} \in \mathbb{R}^{d_{\text{hidden}} \times d_{\text{emb}}}$ and output projection
$W_{\text{out}} \in \mathbb{R}^{d_{\text{emb}} \times d_{\text{hidden}}}$. The input vectors are
sparse activations sampled uniformly over $[-1, 1]$, and the model is trained to
minimize the MSE between its output and the target function. For comparability with previous work, this experiment uses an input vector $\vec{v} \in \mathbb{R}^{100}$,
$d_{\text{hidden}} = 50$, rank $k=1$ matrices, $C = 200$ subcomponents, and an
embedding dimension $d_{\text{emb}} = 1000$.

A naive solution would assign each hidden neuron to one of the $100$ ReLU
functions, but this would perform poorly on the remaining computations. Instead, to
minimize the loss, the model approximates all $100$ computations jointly
\citep{bhagat2025compressed}. Based on the findings of \citet{bhagat2025compressed} and \citet{stochasticparameterdecomposition},
the ground truth for  $W_{\text{in}}$ should assign  one subcomponent 
to be causally important for one input matching their independent structure.
For $W_{\text{out}}$ it is less clear.
APD \citep{AttributionBasedParameterDecomposition} initially expected a
monosemantic assignment, with each subcomponent responsible for one of the
$100$ ReLU computations, while SPD \citep{stochasticparameterdecomposition}
reports a polysemantic decomposition, in which $50$ subcomponents jointly contribute to
all computations and the rest are pruned to near-zero norm,
which is most in line with the result of \citet{bhagat2025compressed}.

\begin{figure}[t]
    \centering
    \includegraphics[width=0.8\columnwidth]{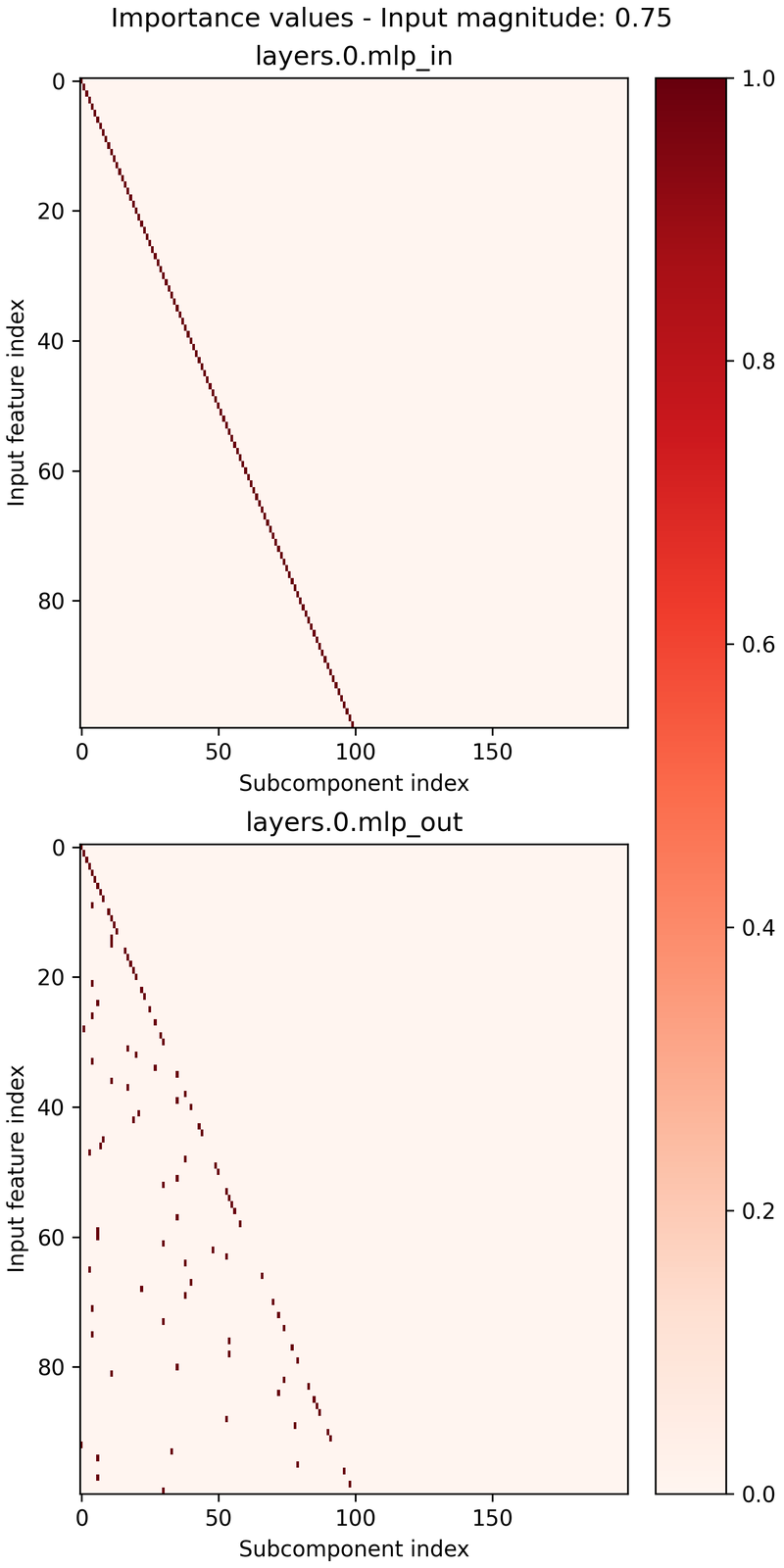}
    \caption{Causal importance values for RSPD on the Toy Model of Compressed Computation,
    with each input activated in isolation at magnitude $0.75$.
    The top heatmap is the first layer $W_{1}$ and the bottom
    heatmap is the second layer $W_{2}$, with rows corresponding to the subcomponent index and
    columns to the causal importance value. The subcomponents are permuted within each panel.}
    \label{fig:cc_importance}
\end{figure}

In its causal importance assignment, RSPD finds a middle ground between SPD and
APD. In $W_{\text{in}}$ it produces a one-hot assignment, matching the ground truth.
In $W_{\text{out}}$ it diverges from SPD: rather than assigning $50$ subcomponents to all computations at once, importance concentrates, with some subcomponents important for several inputs each.
The assignment therefore appears sparser than the computation underneath it actually is
\citep{bhagat2025compressed}, as Figure~\ref{fig:cc_importance} shows.

To examine whether this assignment reflects the underlying decomposition, the
neuron-level contributions of the subcomponents are compared to those of the
target model~\citep{stochasticparameterdecomposition}.

Writing $\mathrm{NC}$ for the neuron contribution,
\begin{align}
\mathrm{NC}_{\text{model}}(i) &= \bigl( W_{U[i,:]}W_{\text{out}} \bigr) \odot \bigl( W_{\text{in}}W_{E[:,i]} \bigr)
\label{eq:neuroncontribution}\\
\mathrm{NC}_{\text{sub}}(i) &= \max_{c}\Bigl[ \bigl( W_{U[i,:]}\textstyle\sum_{c'} W_{\text{out},c'} \bigr) \nonumber\\
&\qquad\qquad \odot \bigl( W_{\text{in},c}\, W_{E[:,i]} \bigr) \Bigr]
\label{eq:subcomponentcontribution}
\end{align}
Where $W_{E[:,i]}$ and $W_{U[i,:]}$ are the $i$-th column and row of the embedding
and unembedding matrices, $c, c' \in \{1,\dots,C\}$ index subcomponents, and $\odot$
denotes elementwise multiplication. The term $W_{U[i,:]}W_{\text{out}}$ measures how
strongly the neurons contribute to the output, and $W_{\text{in}}W_{E[:,i]}$ how
strongly they are activated by column $i$. A neuron contributes to column $i$'s
computation only when both signals are strong; if either is small, its contribution
is negligible.

\begin{figure}[t]
    \centering
    \includegraphics[width=\columnwidth]{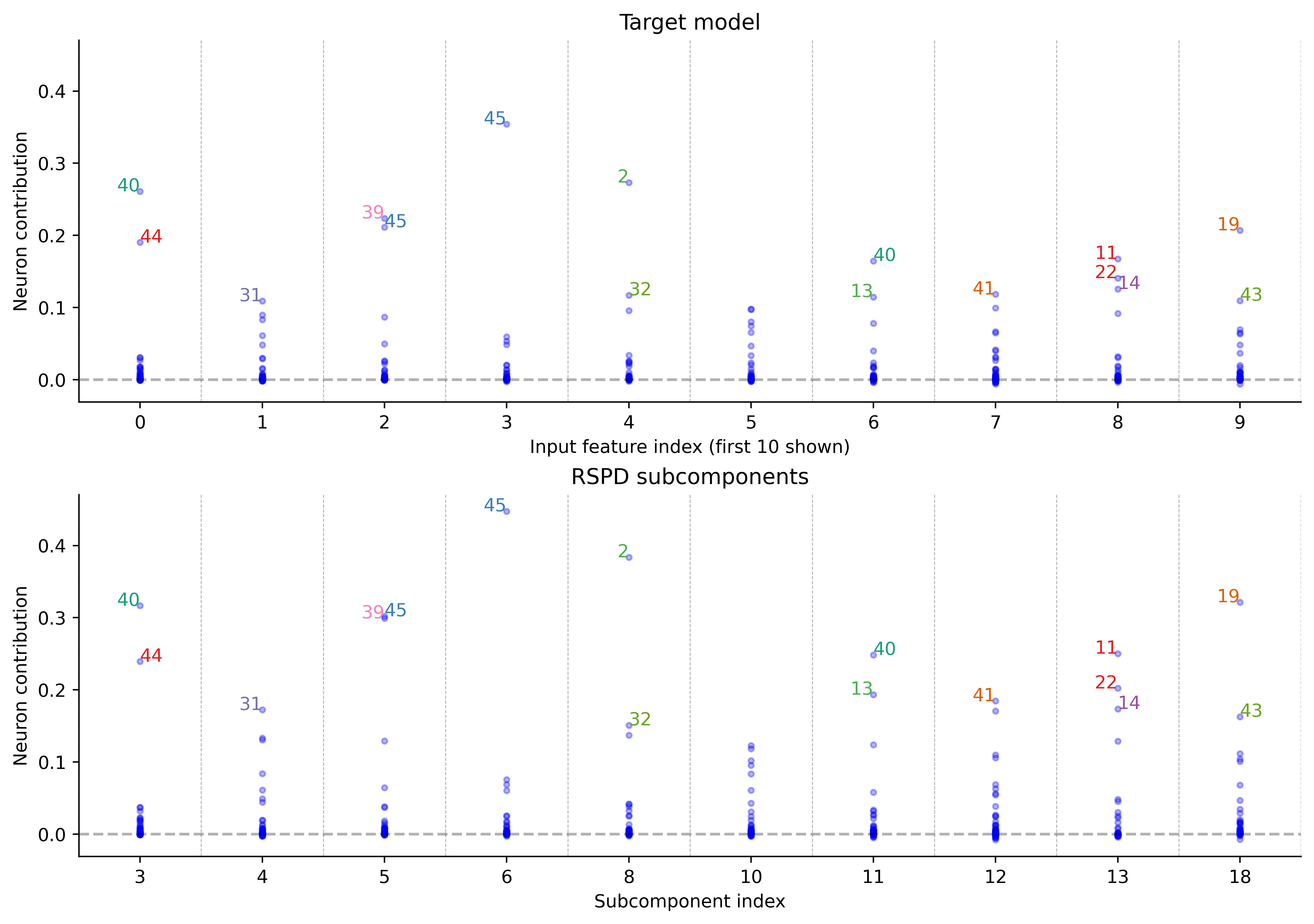}
     \caption{Neuron-level contributions for The Toy Model of Compressed Computation, shown for the
    first ten input columns of $W_{in}$. The top row is computed from Equation~\eqref{eq:neuroncontribution},
    and the bottom row from Equation~\eqref{eq:subcomponentcontribution}.}
    \label{fig:cc_contribution}
\end{figure}

In this case, RSPD replicates the target model's structure. For
every input there is a subcomponent that projects through the same hidden neurons
as in the target model. This is accompanied, however, by some misalignment in
contribution strength. Despite the correct hidden-neuron assignment, the magnitudes
are over- or under-represented (Figure~\ref{fig:cc_contribution}). This is consistent
with the lower ML2R seen in TMS and paired TMS, and occurs even though the
faithfulness and reconstruction losses are near-zero.

\subsubsection{Subcomponent norm distribution}
\begin{figure}[t]
    \includegraphics[width=\columnwidth]{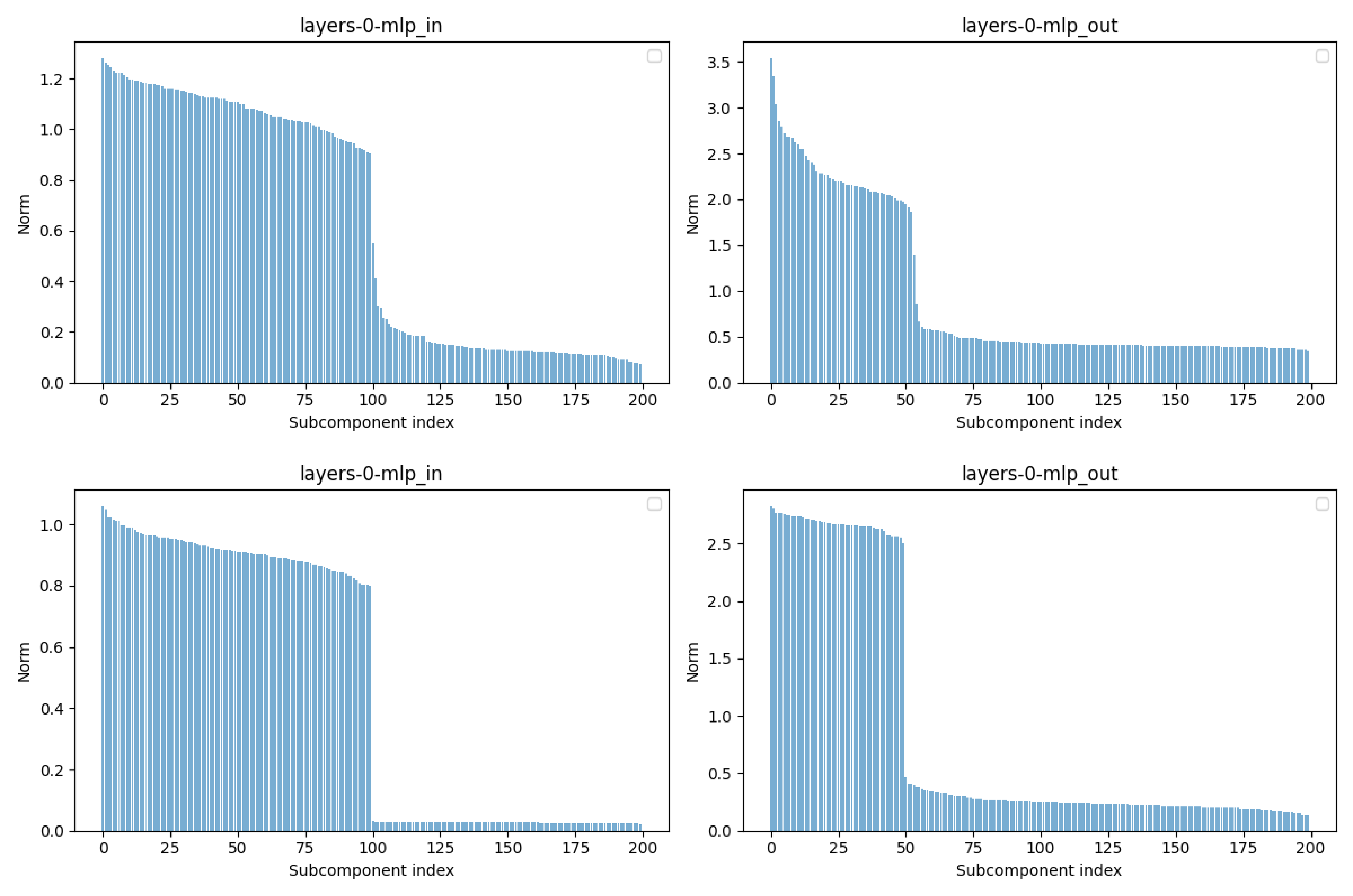}
    \caption{Subcomponent norm distributions for RSPD (top) and SPD (bottom). Norms are computed using the Frobenius Norm.}
    \label{fig:CC_norms}
\end{figure}

Apart from the neuron-contribution misalignment, the RSPD decomposition shows a more
gradual norm distribution across subcomponents than SPD. The $100$ and $50$ causally
important subcomponents of $W_{\text{in}}$ and $W_{\text{out}}$, respectively, carry the
bulk of each layer's norm, but a longer tail of causally unimportant subcomponents retains
non-negligible norm, particularly in the first layer~(Figure~\ref{fig:CC_norms}).

\begin{figure}[t]
    \centering
    \includegraphics[width=\columnwidth]{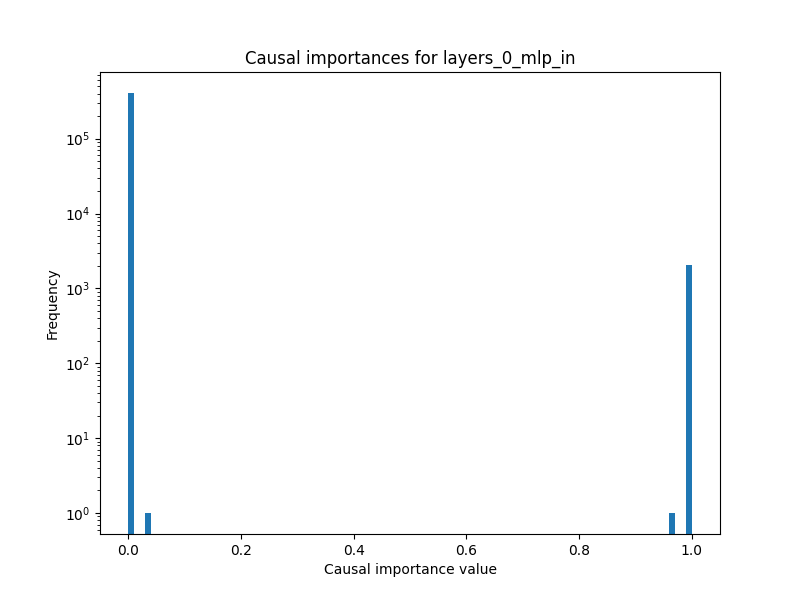}
    \hfill
    \caption{Histograms of the causal importance for the RSPD decomposition, taken over a
    single batch at the end of training, for $W_{\text{in}}$. Shown in logarithmic scale.
    Training was done with batch size $2048$ and $200$ subcomponents resulting in $409600$ total values shown.}
    \label{fig:CC_causal_importance_hist}
\end{figure}

An initial hypothesis for why the RSPD architecture failed to produce zero norms
for the causally unimportant subcomponents, was that unlike the hard-sigmoid gating used in SPD, the Softmax distribution does not produce exact zeros.
However, the histogram over causal importance rules out this explanation.
The learned importance assignments are bimodal, with all values
concentrated at either $0$ or $1$. (Figure \ref{fig:CC_causal_importance_hist})
The absence of hard-zero norms therefore seems
not to arise from the gating distribution itself, but rather from how
reconstruction mass is distributed across subcomponents during optimization.

\subsection{Toy Model of Geometry}
The toy model of geometry was trained for 40{,}000 epochs, with AdamW, a learning rate of $10^{-3}$ scheduled through cosine decay.
Each simplex had coordinates sampled uniformly from $[0,1]$ with probability $p=0.4$ and zero with probability $1-p$.
If the randomly generated points did not form a simplex, then the simplex was redrawn.

\paragraph{Decomposition Hyperparameters:}
\renewcommand\labelitemi{\tiny$\bullet$}
\begin{itemize}
    \setlength\itemsep{0em}
    \item Optimizer: Adam, with a learning rate of $2 \times 10^{-3}$ scheduled using cosine decay.
    \item Training duration: 40{,}000 steps, with a batch size of 4{,}096
    \item Data distribution: Following the data distribution of the model.
    \item Transformer parameters: The importance transformer consisted of a single attention head, with a hidden dimension of 32, scaled by $4$ in the feedforward layer. 
    \item Loss coefficients: $\mathcal{L}_{\text{faithfulness}}=1$, $\mathcal{L}_{\text{Stochastic-recon}}=1$, $\mathcal{L}_{\text{Stochastic-recon-layerwise}}=1$, $\mathcal{L}_{\text{minimality}}$ was swept from $10^{-1}$ to $10^{-6}$ in steps of $10^{-1}$.
    \item Ranks: The rank was swept from $1$ to $8$ in steps of $1$, with the minimality coefficient fixed at $10^{-5}$ for SPD and $10^{-3}$ for RSPD.
\end{itemize}

All decompositions were trained on a single NVIDIA GeForce RTX 4070 SUPER. Runtimes vary widely across settings. The full set of $81$ runs amounts to on the order of $100$ GPU-hours.

\section{Reducibility}
\label{app:reducibility}
A feature $f: \mathcal{X} \to \mathbb{R}^d$ is \emph{reducible} into
$G: \mathcal{X} \to \mathbb{R}^{d_1}$ and $H: \mathcal{X} \to \mathbb{R}^{d-d_1}$, with
$0 < d_1 < d$, if there is an orthonormal $R \in \mathbb{R}^{d \times d}$ and
$v \in \mathbb{R}^d$ with
\begin{equation}
R f + v = \begin{pmatrix} G \\ H \end{pmatrix}
\label{eq:reducibility}
\end{equation}
such that either $G$ and $H$ are independent,
$P(G \in A_G, H \in A_H) = P(G \in A_G)P(H \in A_H)$ for all measurable $A_G, A_H$, or they
are mutually exclusive, $P(G \neq 0, H \neq 0) = 0$. A feature satisfying neither is
\emph{irreducible}.

\section{Decomposition-quality metrics}
\label{app:metrics}
Mean max cosine similarity measures directional alignment between each target column and
its best-matching subcomponent,
\begin{equation}
\text{MMCS} = \frac{1}{d_{\text{in}}} \sum_{j=1}^{d_{\text{in}}} \max_{c}
\frac{ W_{c,[:,j]} \cdot W_{:,j} }{ \| W_{c,[:,j]} \|_2 \, \| W_{:,j} \|_2 },
\label{eq:mmcs}
\end{equation}
where $1$ means every target column has a perfectly aligned subcomponent.
The mean $L_2$ ratio compares the norm of each target column's best-aligned subcomponent
to the norm of the column itself,
\begin{equation}
    \text{ML2R} = \frac{1}{d_{\text{in}}} \sum_{j=1}^{d_{\text{in}}}
    \frac{ \| W_{\mathrm{mcs}(j),[:,j]} \|_2 }{ \| W_{:,j} \|_2 },
    \label{eq:ml2r}
\end{equation}
where $\mathrm{mcs}(j) = \arg\max_{c}$ of the MMCS expression for column $j$, i.e.\ the
subcomponent selected by directional alignment. A ratio near $1$ indicates that $W_{:,j}$ is
fully captured by that subcomponent. Values below $1$ indicate shrinkage, in which the
subcomponent carries less magnitude than the target column; values above $1$ indicate the
opposite. Both are failures of magnitude recovery, so $|\text{ML2R}-1|$ rather than
$\text{ML2R}$ is the quantity of interest, and a method scoring $1.175$ is no better than
one scoring $0.825$.

\section{Additional figures}
\label{app:figures}
\subsection{SPD: Sweep over minimality coefficients}

\begin{figure}[t]
    \centering
    \includegraphics[width=\columnwidth]{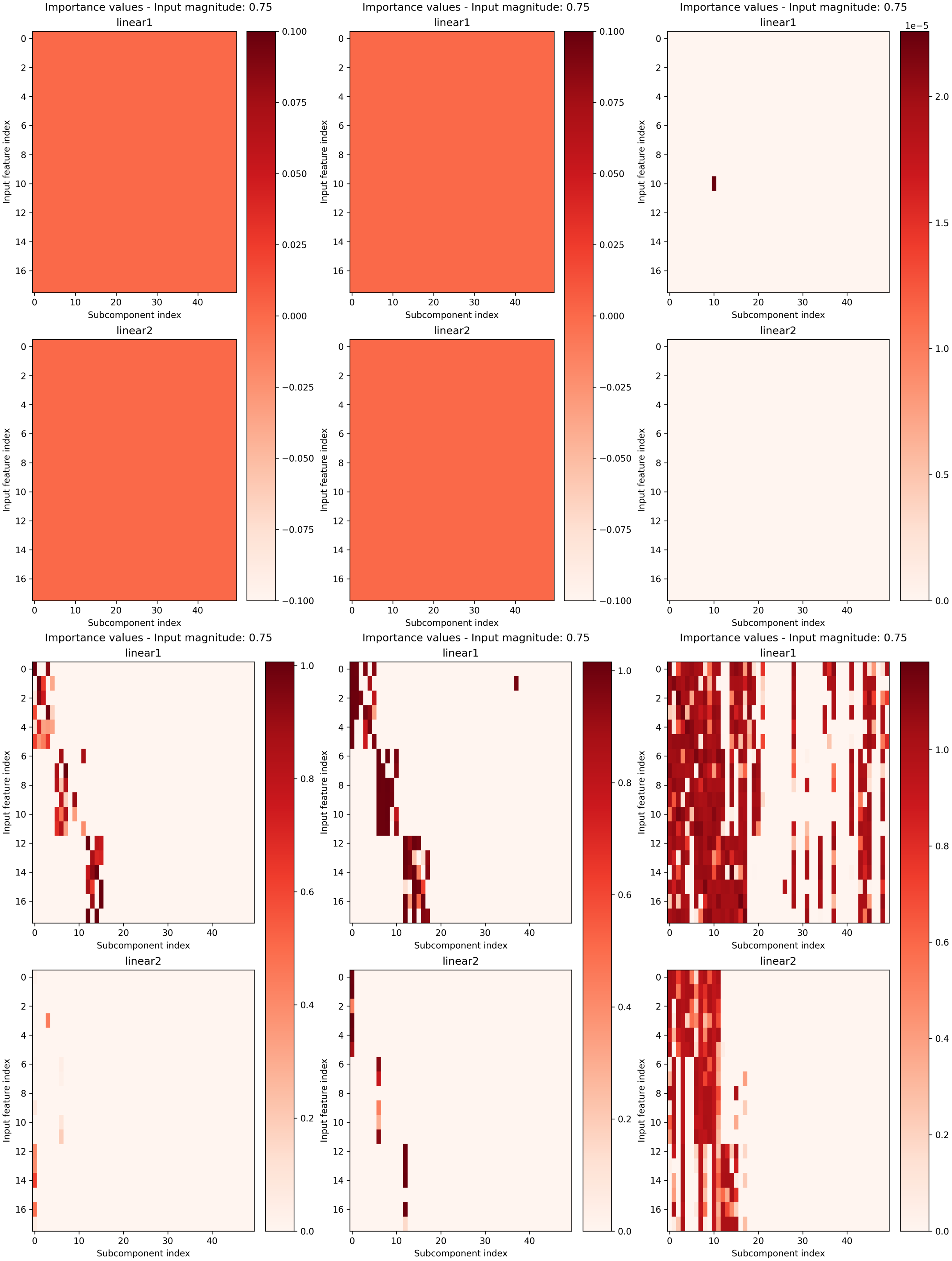}
    \caption{Causal importance values for SPD across the minimality sweep, with each input activated
    in isolation at magnitude $0.75$ and the resulting importance over subcomponents.
    The panels correspond to $\beta_3$ values from $10^{-1}$ to $10^{-6}$. Within each panel
    the top heatmap is the first layer $W_{1}$ (labelled linear1) and the bottom
    heatmap is the second layer $W_{2}$ (linear2), with rows corresponding to the subcomponent index and
    columns corresponding to the causal importance value. The subcomponents are permuted within each panel.}
    \label{appendix:SPD_minimality_sweep}
\end{figure}

\begin{figure*}[t]
    \centering
    \includegraphics[width=0.9\linewidth]{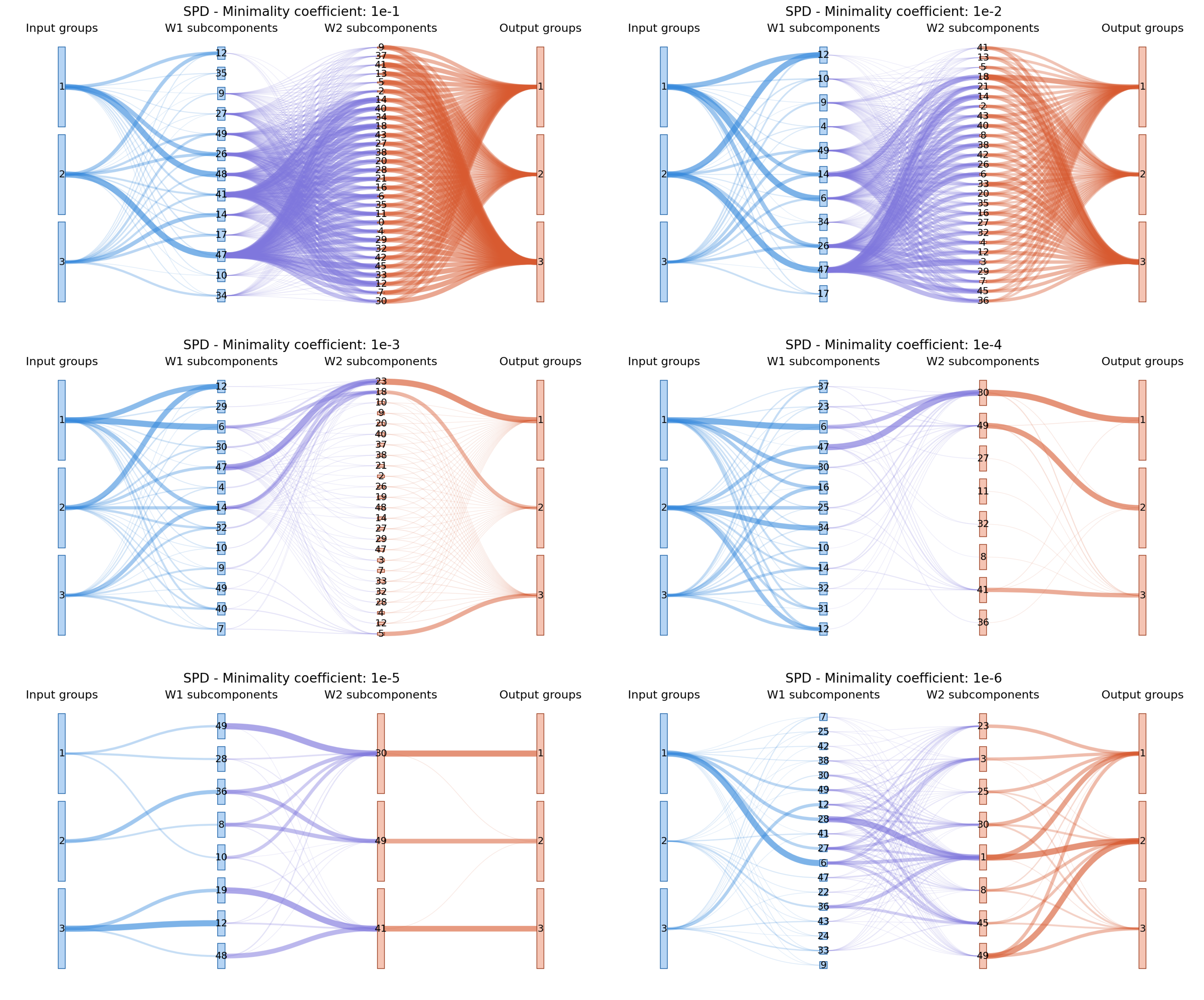}
    \caption{Overview of routing patterns for SPD at rank one, with the minimality
    coefficient varied over $10^{-1}$ to $10^{-6}$ (left to right). Within each panel, only the
    subcomponents accounting for $80\%$ of the total $L_1$ norm in each layer are shown. The left
    edges, from each input group $g$ to a first-layer subcomponent $c$, give
    $\sum_{i=1}^{d_{\text{hidden}}} \rho^{l}_{c,[i,g]}$, the total contribution of group $g$ to
    subcomponent $c$ across all hidden neurons. The middle edges give the routing matrix
    $\Psi_{c',c}$, how strongly each first-layer subcomponent routes into each second-layer
    subcomponent. The right edges, from a second-layer subcomponent $c$ to each output $o$, are given by
    $\sum_{i=1}^{d_{\text{hidden}}} W_{\text{out},c,[o,i]}$.
    Within each panel, edge widths are scaled to the largest edge in each of the three
    edge sets, so they are comparable within a set but not across sets or panels.}
    \label{appendix:SPD_minimality_io}
\end{figure*}

Figure~\ref{appendix:SPD_minimality_sweep} shows SPD's causal importance values over the full sweep $\beta_3 \in [10^{-1}, 10^{-6}]$; Figure~\ref{fig:min_spd} in the main text reproduces the three panels $[10^{-3}, 10^{-5}, 10^{-6}]$.
Figure~\ref{appendix:SPD_minimality_io} gives the corresponding routing patterns, of which the $10^{-3}$ and $10^{-5}$ panels appear in Figure~\ref{fig:softmax_spd_minimality_sweep_condensed}.

\subsection{SPD: Sweep over ranks for fixed minimality}

\begin{figure}[t]
    \centering
    \includegraphics[width=\columnwidth]{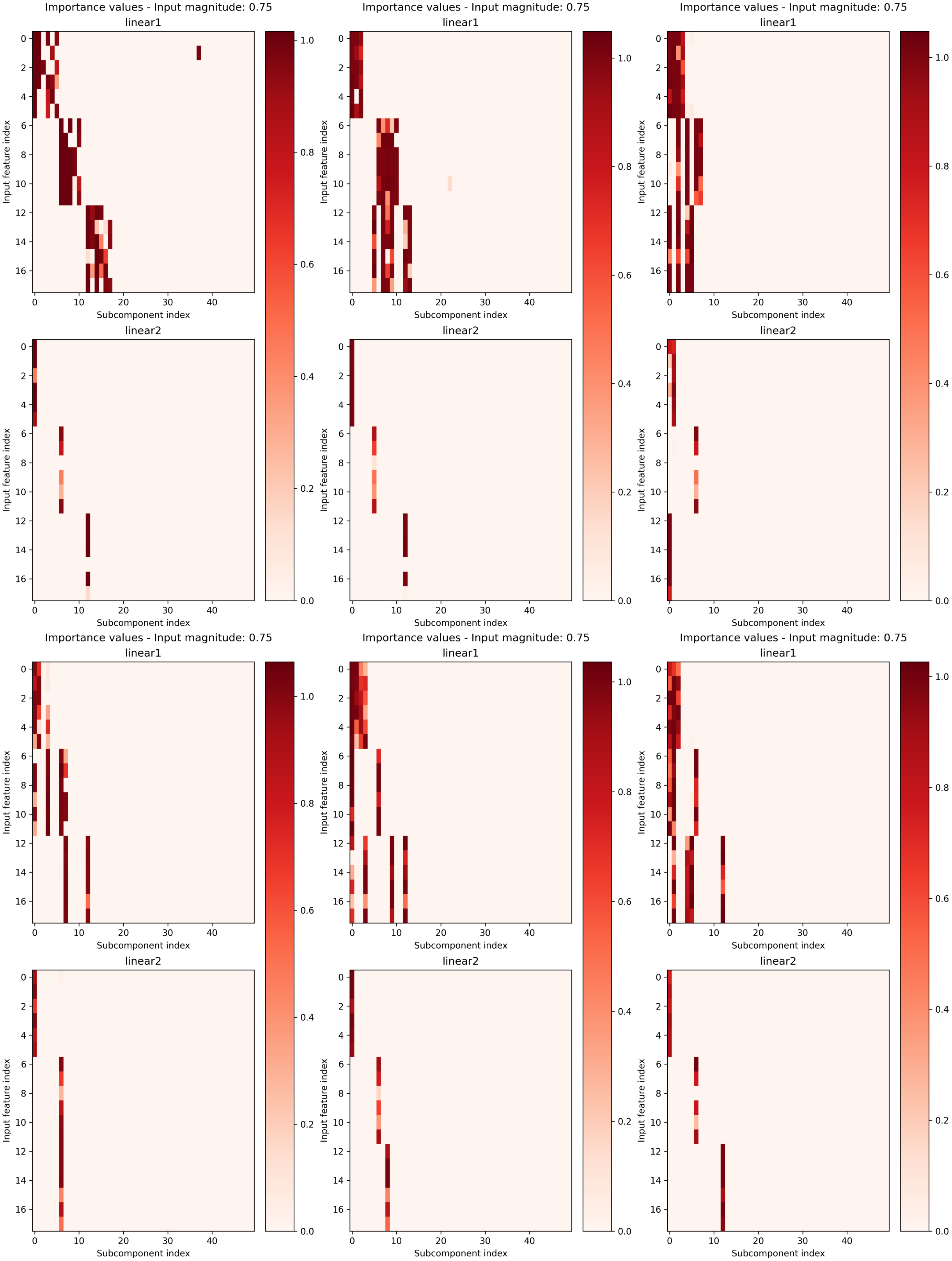}
    \caption{Causal importance values for SPD across the rank sweep, with minimality coefficient $\beta_{3} = 10^{-5}$. Each input activated
    in isolation at magnitude $0.75$ and the resulting importance over subcomponents.
    The panels correspond to the rank values from $1$ to $8$. Within each panel
    the top heatmap is the first layer $W_{1}$ (labelled linear1) and the bottom
    heatmap is the second layer $W_{2}$ (linear2), with rows corresponding to the subcomponent index and
    columns corresponding to the causal importance value. The subcomponents are permuted within each panel.}
    \label{appendix:SPD_rank_sweep}
\end{figure}

\begin{figure*}[t]
    \centering
    \includegraphics[width=0.9\linewidth]{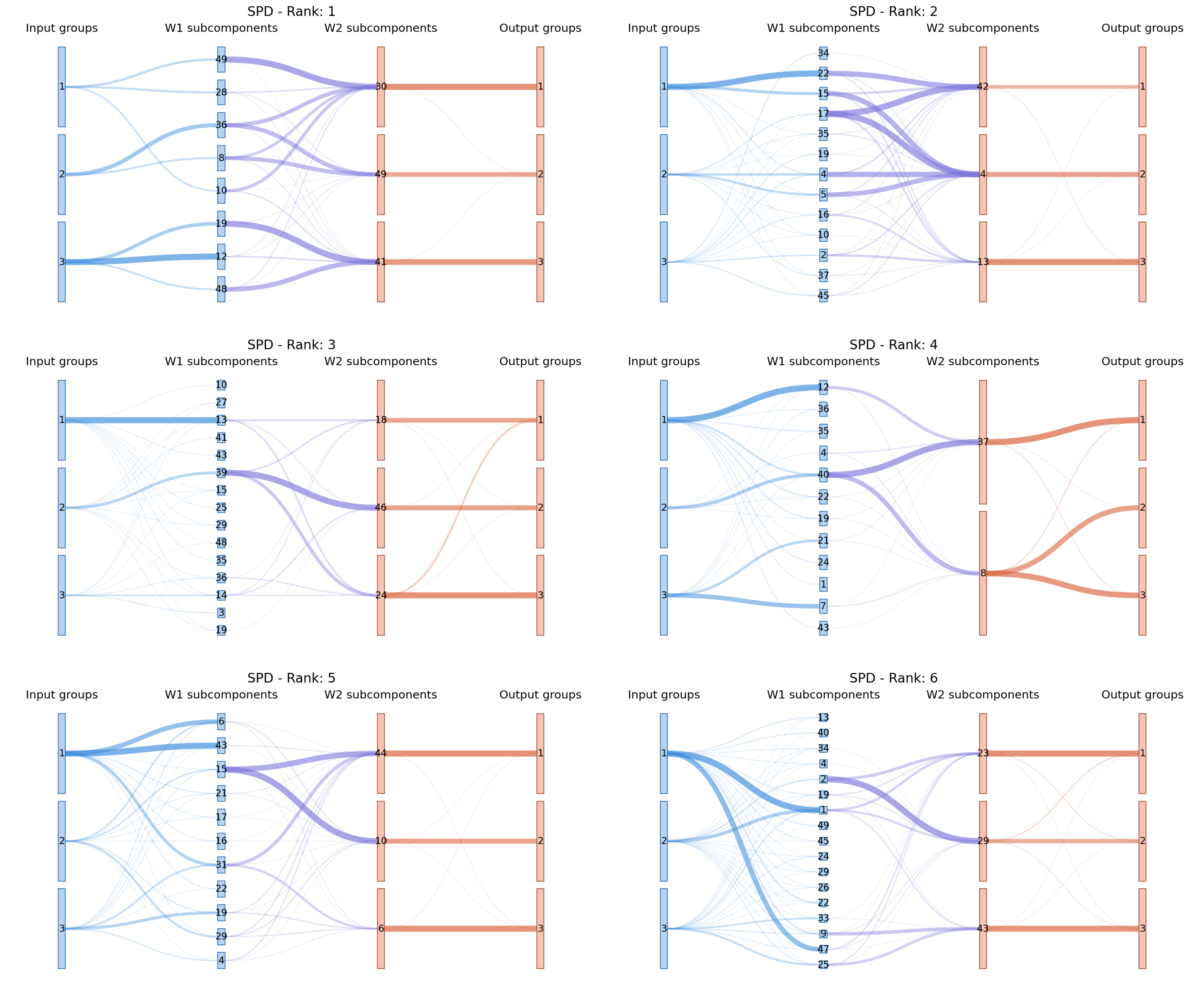}
    \caption{Overview of routing patterns for SPD across rank values from 1 to 8, with the minimality
    coefficient fixed at $10^{-5}$ (left to right). Within each panel, only the
    subcomponents accounting for $80\%$ of the total $L_1$ norm in each layer are shown. The left
    edges, from each input group $g$ to a first-layer subcomponent $c$, give
    $\sum_{i=1}^{d_{\text{hidden}}} \rho^{l}_{c,[i,g]}$, the total contribution of group $g$ to
    subcomponent $c$ across all hidden neurons. The middle edges give the routing matrix
    $\Psi_{c',c}$, how strongly each first-layer subcomponent routes into each second-layer
    subcomponent. The right edges, from a second-layer subcomponent $c$ to each output $o$, are given by
    $\sum_{i=1}^{d_{\text{hidden}}} W_{\text{out},c,[o,i]}$. Within each panel, edge widths are scaled to the largest edge in each of the three
    edge sets, so they are comparable within a set but not across sets or panels.}
\label{fig:spd_rank_minimality_sweep}
\end{figure*}

Figure~\ref{appendix:SPD_rank_sweep} shows SPD's causal importance values across ranks $1$--$8$ at $\beta_3 = 10^{-5}$, and Figure~\ref{fig:spd_rank_minimality_sweep} the corresponding routing patterns. Both are referenced from \S\ref{sub:results:tmg}.

\subsection{RSPD: Sweep over minimality coefficients}

\begin{figure}[t]
    \centering
    \includegraphics[width=\columnwidth]{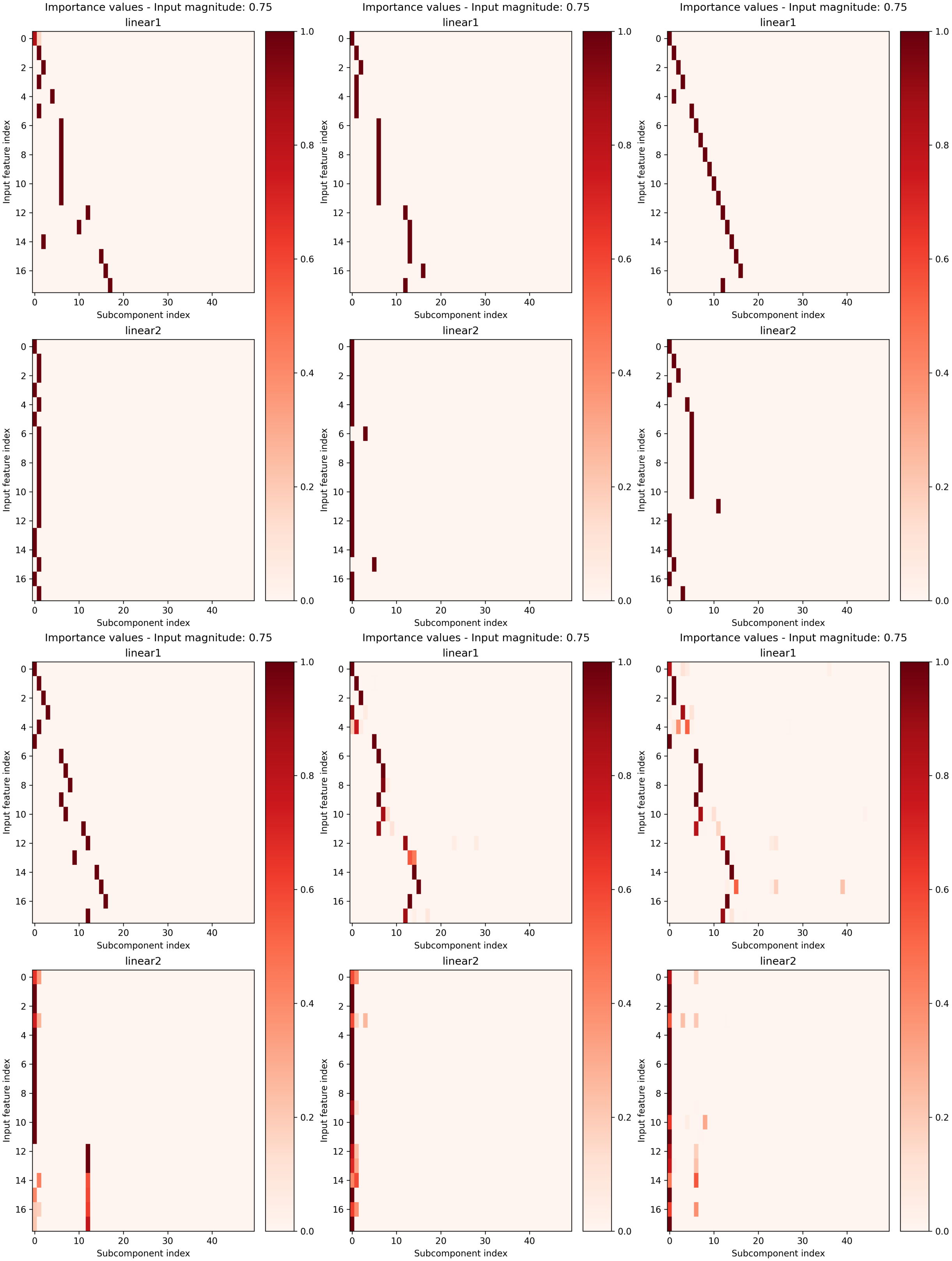}
    \caption{Causal importance values for RSPD with attention across the minimality sweep, with each input activated
    in isolation at magnitude $0.75$ and the resulting importance over subcomponents.
    The panels correspond to $\beta_3$ values from $10^{-1}$ to $10^{-6}$. Within each panel
    the top heatmap is the first layer $W_{1}$ (labelled linear1) and the bottom
    heatmap is the second layer $W_{2}$ (linear2), with rows corresponding to the subcomponent index and
    columns corresponding to the causal importance value. The subcomponents are permuted within each panel.}
    \label{appendix:RSPD_minimality_sweep}
\end{figure}

\begin{figure*}[t]
    \centering
    \includegraphics[width=0.9\linewidth]{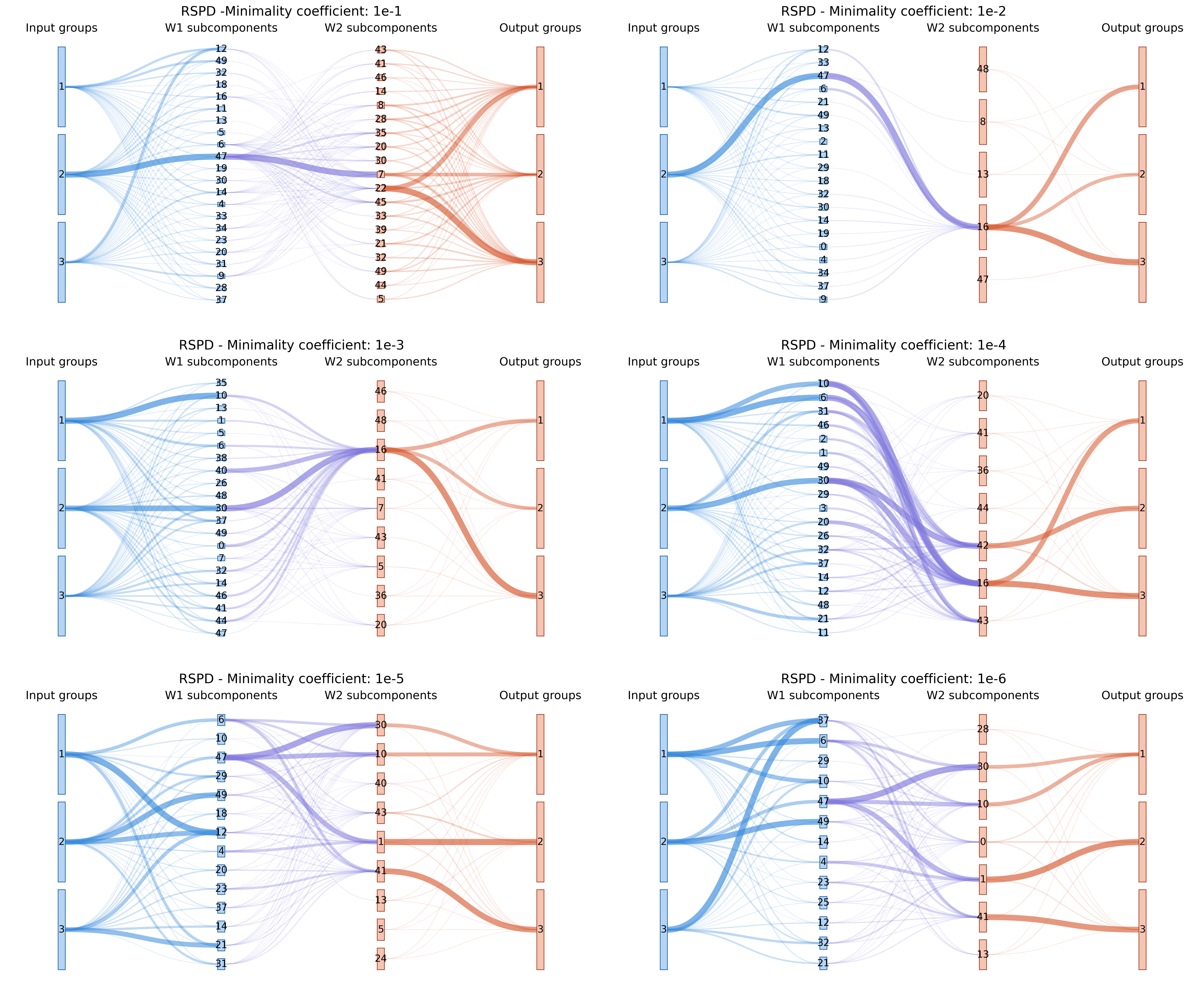}
    \caption{Overview of routing patterns for RSPD at rank one, with the minimality
    coefficient varied over $10^{-1}$ to $10^{-6}$ (left to right). Within each panel, only the
    subcomponents accounting for $80\%$ of the total $L_1$ norm in each layer are shown. The left
    edges, from each input group $g$ to a first-layer subcomponent $c$, give
    $\sum_{i=1}^{d_{\text{hidden}}} \rho^{l}_{c,[i,g]}$, the total contribution of group $g$ to
    subcomponent $c$ across all hidden neurons. The middle edges give the routing matrix
    $\Psi_{c',c}$, how strongly each first-layer subcomponent routes into each second-layer
    subcomponent. The right edges, from a second-layer subcomponent $c$ to each output $o$, are given by
    $\sum_{i=1}^{d_{\text{hidden}}} W_{\text{out},c,[o,i]}$. Within each panel, edge widths are scaled to the largest edge in each of the three
    edge sets, so they are comparable within a set but not across sets or panels.}
    \label{appendix:RSPD_minimality_io}
\end{figure*}

Figure~\ref{appendix:RSPD_minimality_sweep} shows the same sweep for RSPD, condensed in Figure~\ref{fig:min_rspd}, and Figure~\ref{appendix:RSPD_minimality_io} the corresponding routing patterns. Comparing the two makes the dissociation visible across the whole sweep: the importance assignment is near one-hot at $\beta_3 = 10^{-3}$ while the routing at the same setting funnels every first-layer subcomponent through a single second-layer one.

\subsection{RSPD: Sweep over ranks for fixed minimality}

\begin{figure}[t]
    \centering
    \includegraphics[width=\columnwidth]{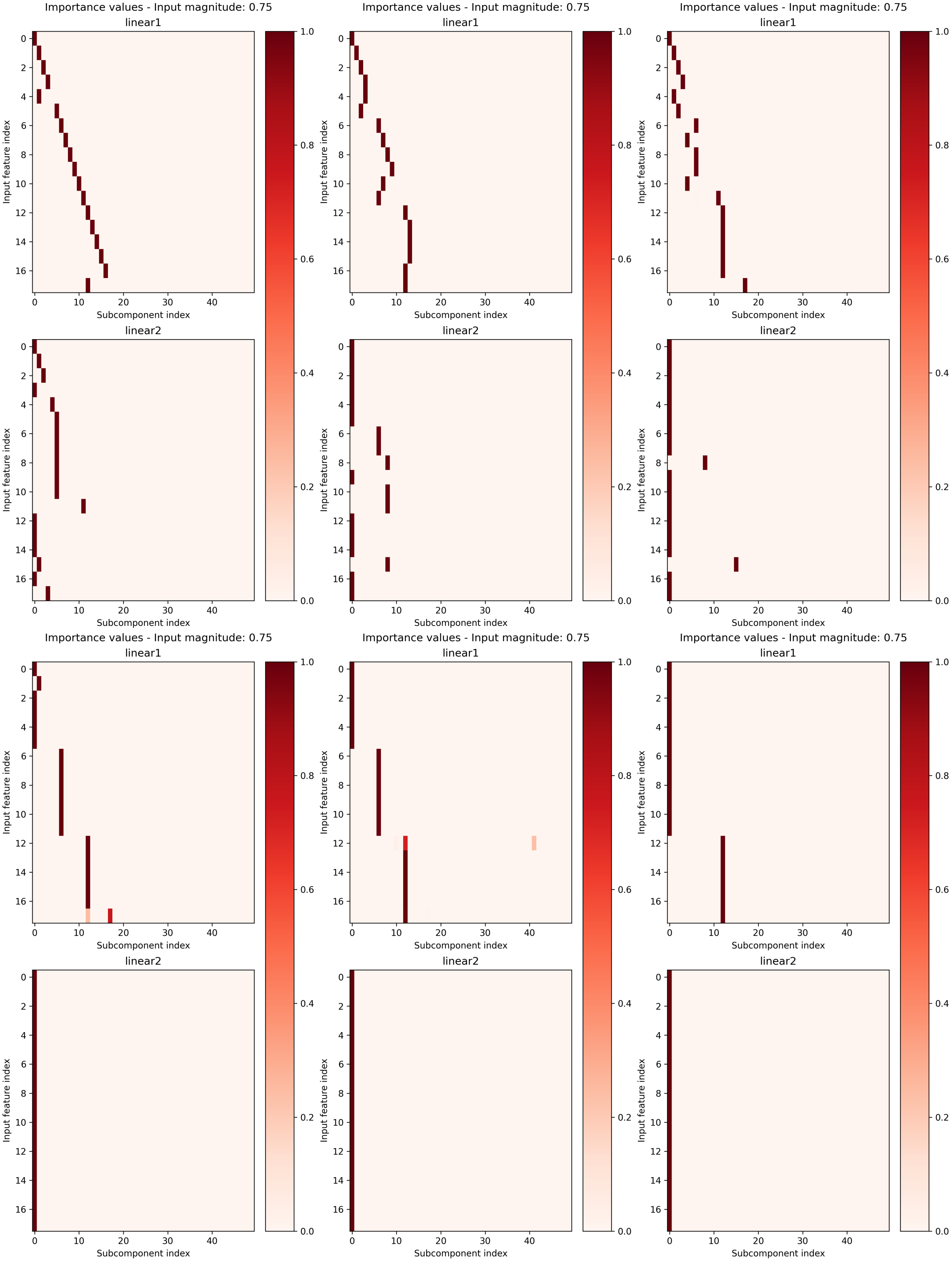}
    \caption{Causal importance values for RSPD with attention across the rank sweep, with minimality coefficient $\beta_{3} = 10^{-3}$. Each input activated
    in isolation at magnitude $0.75$ and the resulting importance over subcomponents.
    The panels correspond to the rank values from $1$ to $8$. Within each panel
    the top heatmap is the first layer $W_{1}$ (labelled linear1) and the bottom
    heatmap is the second layer $W_{2}$ (linear2), with rows corresponding to the subcomponent index and
    columns corresponding to the causal importance value. The subcomponents are permuted within each panel.}
    \label{appendix:RSPD_rank_sweep}
\end{figure}

\begin{figure*}[t]
    \centering
    \includegraphics[width=0.9\linewidth]{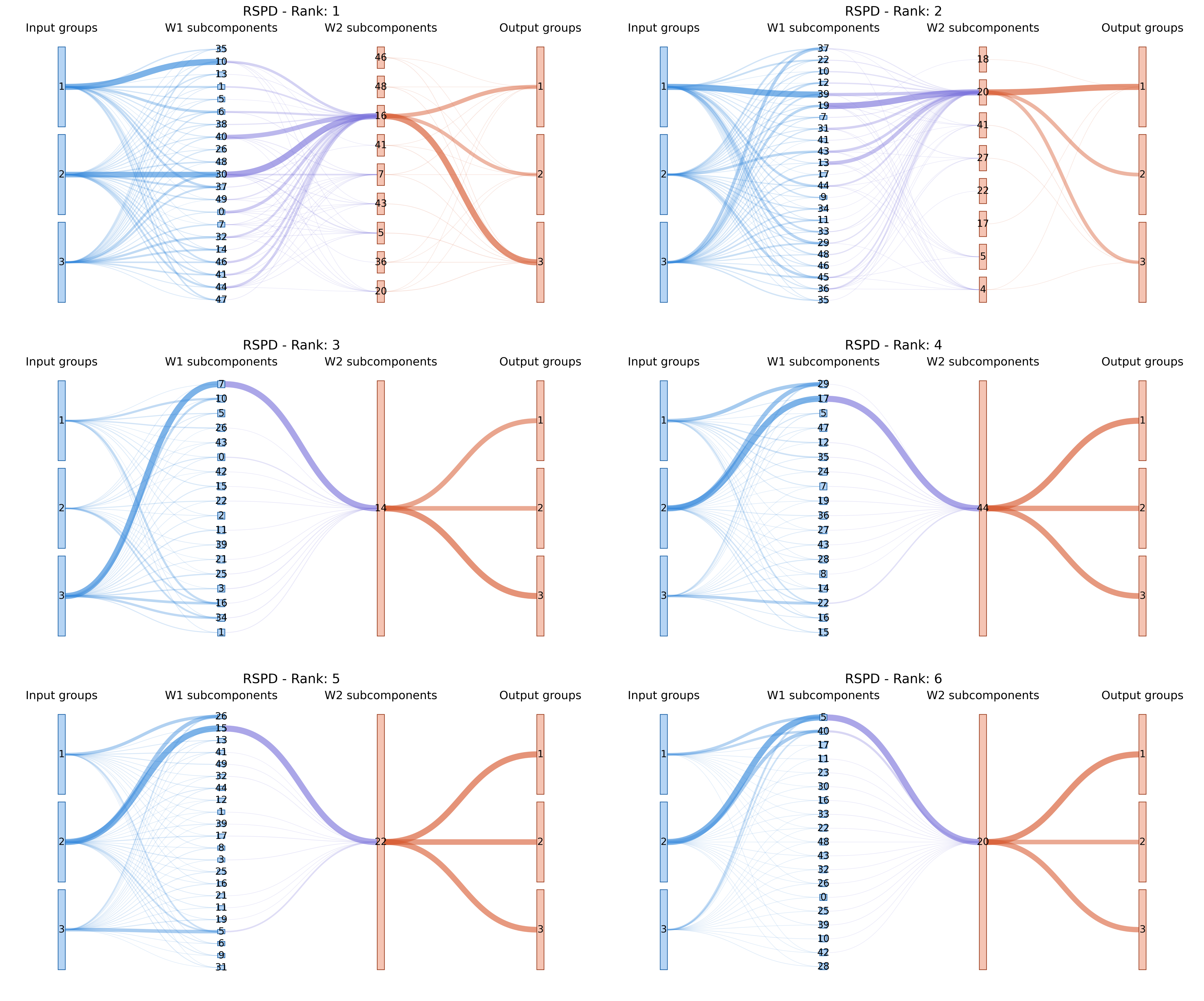}
    \caption{Overview of routing patterns for RSPD across ranks 1 to 8, with the minimality
    coefficient fixed at $10^{-3}$ (left to right). Within each panel, only the
    subcomponents accounting for $80\%$ of the total $L_1$ norm in each layer are shown. The left
    edges, from each input group $g$ to a first-layer subcomponent $c$, give
    $\sum_{i=1}^{d_{\text{hidden}}} \rho^{l}_{c,[i,g]}$, the total contribution of group $g$ to
    subcomponent $c$ across all hidden neurons. The middle edges give the routing matrix
    $\Psi_{c',c}$, how strongly each first-layer subcomponent routes into each second-layer
    subcomponent. The right edges, from a second-layer subcomponent $c$ to each output $o$, are given by
    $\sum_{i=1}^{d_{\text{hidden}}} W_{\text{out},c,[o,i]}$. Within each panel, edge widths are scaled to the largest edge in each of the three
    edge sets, so they are comparable within a set but not across sets or panels.}
    \label{appendix:RSPD_rank_io}
\end{figure*}

Figure~\ref{appendix:RSPD_rank_sweep} shows RSPD's causal importance values across ranks $1$--$8$ at $\beta_3 = 10^{-3}$, and Figure~\ref{appendix:RSPD_rank_io} the corresponding routing patterns; \S\ref{sub:results:tmg} reads the two against each other.

\subsection{Additional TMS and Geometry figures}

\begin{figure*}[t]
    \centering
    \includegraphics[width=\linewidth]{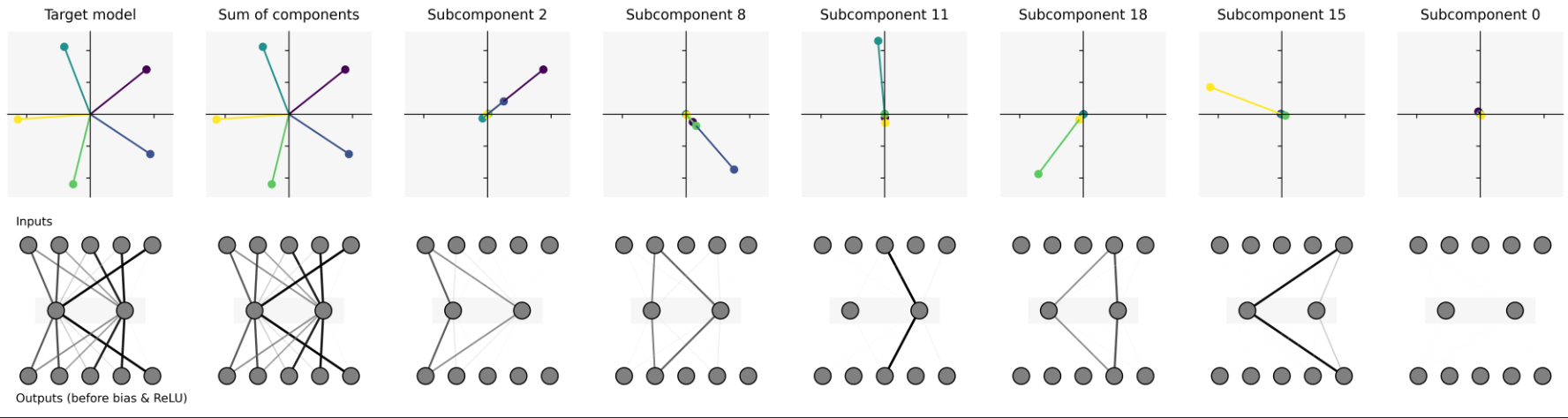}
    \caption{Decomposition of $\mathrm{TMS}_{5\text{-}2}$ using RSPD. The first two
    panels show the target model's weight columns and the sum of the learned
    subcomponents; subsequent panels show individual subcomponents, ordered by
    decreasing norm. Although $20$ subcomponents are allocated, only the first $5$ have
    large norm. Each active subcomponent recovers primarily one feature direction, with
    minor leakage across subcomponents.}
    \label{fig:tms_5_2}
\end{figure*}

\begin{figure}[t]
    \centering
    \includegraphics[width=\columnwidth]{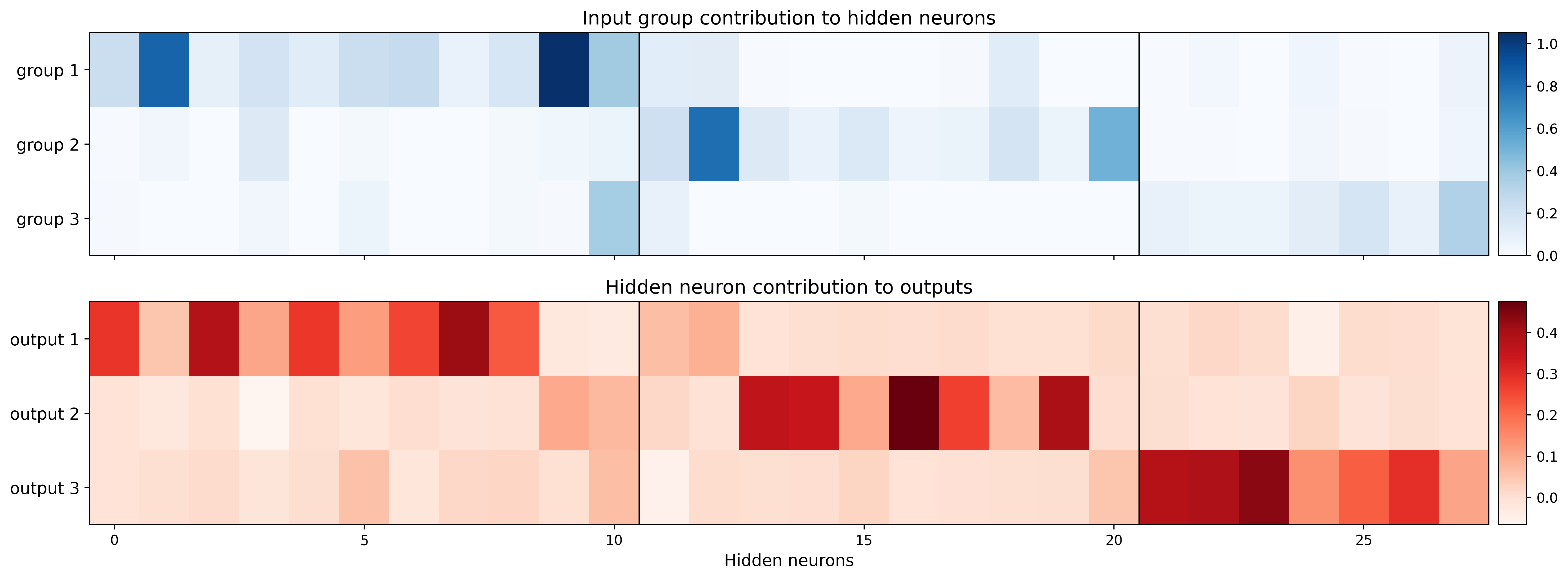}
    \caption{Routing structure of the trained network. Top: the input-side contribution
    $\rho_{[i,g]}$ of each simplex group $g$ to each hidden neuron $i$. Bottom: the
    output-side contribution $W_{\text{out},[o,i]}$ of each neuron to each output $o$. Only
    neurons with $\rho_{[i,g]} > 0.05$ for some group and $W_{\text{out},[o,i]} > 0.05$ for
    some output are shown, ordered by $\rho_{[i,g]}$.}
    \label{fig:simplex_target_structure}
\end{figure}

\begin{figure}[t]
    \centering
    \includegraphics[width=\columnwidth]{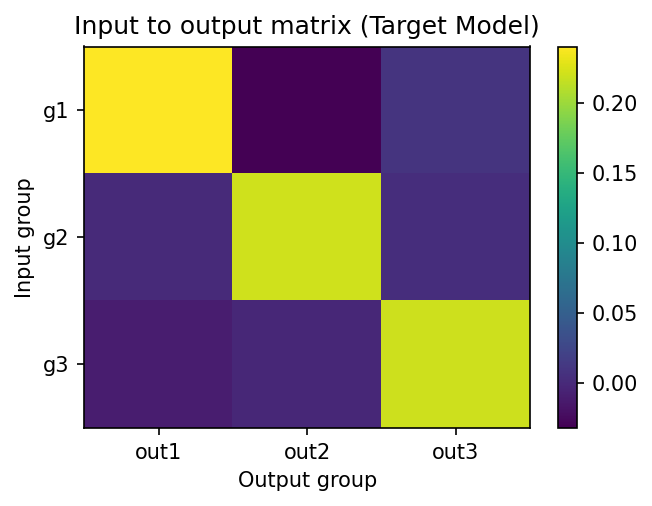}
    \caption{Group-to-output response of the trained network. Each entry
    $P_{g,:} = \tfrac{1}{N}\sum_{n} \big[\, W_{\text{out}}\,\mathrm{ReLU}(W_{\text{in}}\, x^{(g)}_n)\,\big]$
    is the mean output when only simplex $g$ is active, with all other coordinates zeroed,
    averaged over $N = 200$ samples.}
    \label{fig:simplex_group_output}
\end{figure}

\begin{figure}[t]
    \centering
    \includegraphics[width=0.48\columnwidth]{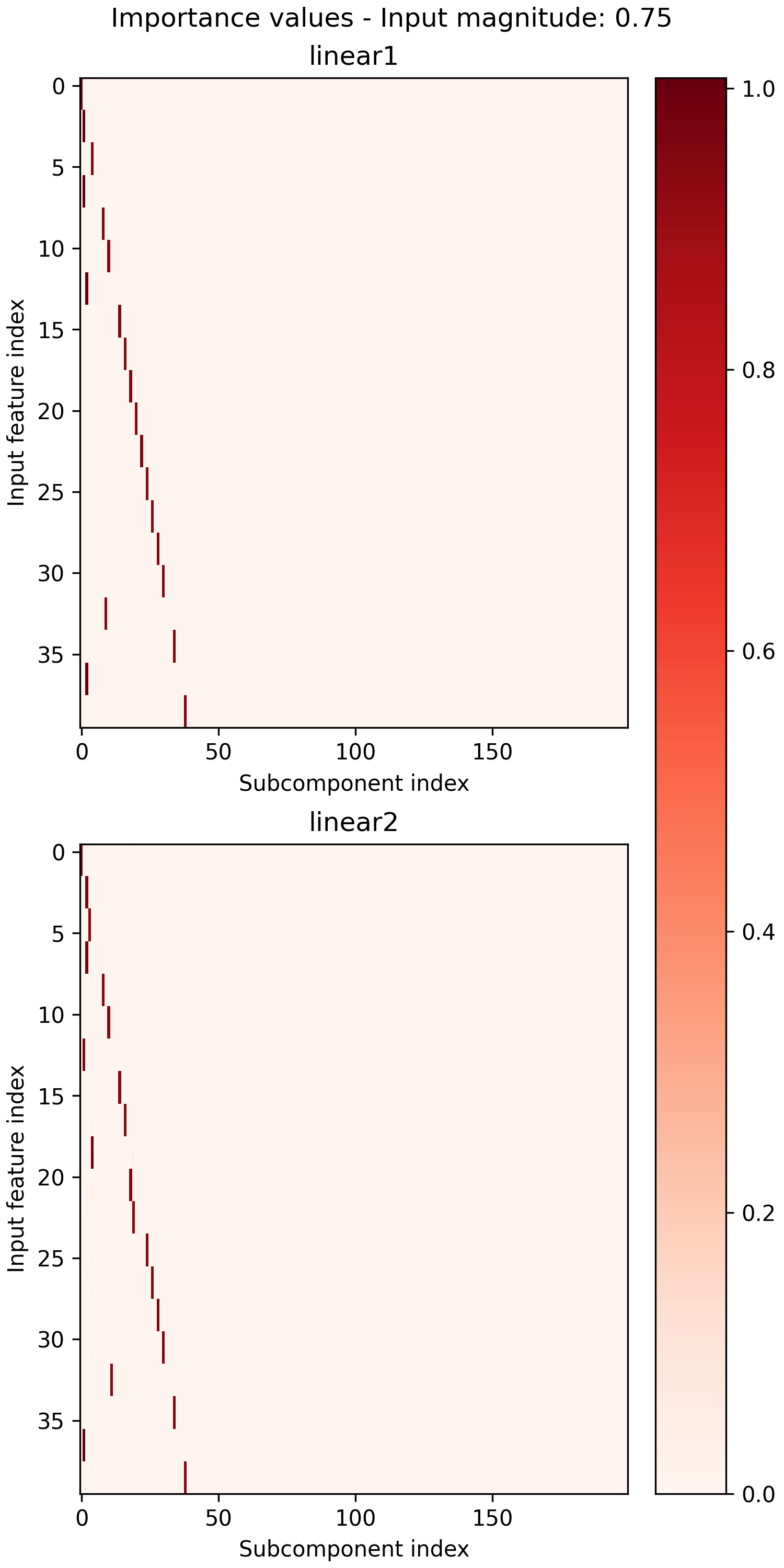}\hfill
    \includegraphics[width=0.48\columnwidth]{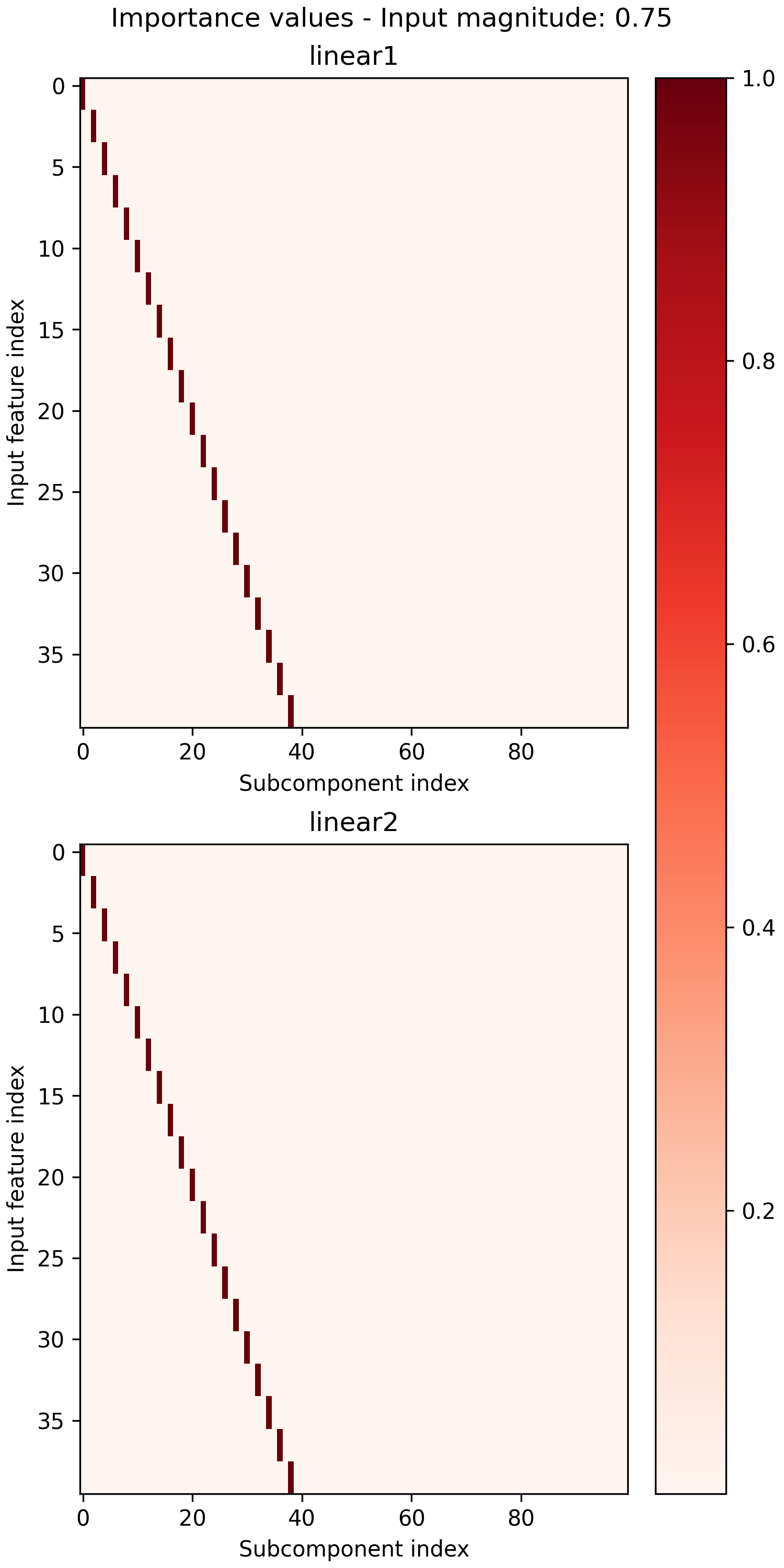}
    \caption{SPD (left) and RSPD (right) decompositions of the paired TMS model. Each
    input is activated in isolation at magnitude $0.75$. Despite $W$ being shared across
    both layers, two sets of subcomponents are learnt, one per layer: the top heatmap is
    the first layer, the bottom the second, with rows indexing subcomponents and columns
    the causal importance value. Subcomponents are permuted within each panel to make the
    block structure visible. SPD was trained with $200$ subcomponents and RSPD with
    $100$, as these yielded the best results for each method.}
    \label{fig:both}
\end{figure}

Figure~\ref{fig:tms_5_2} shows the $\mathrm{TMS}_{5\text{-}2}$ decomposition and Figure~\ref{fig:both} the paired $\mathrm{TMS}_{40\text{-}10}$ decompositions, with Table~\ref{tab:tms-paired-cosine-similarity} giving the within- and across-group cosine similarities that establish the collapse onto one direction. Figures~\ref{fig:simplex_target_structure} and~\ref{fig:simplex_group_output} characterize the trained Toy Model of Geometry target network.

\begin{table}[t]
\centering
\footnotesize
\setlength{\tabcolsep}{6pt}
\begin{tabular}{lcc}
\toprule
Group        & Mean    & Std Dev \\
\midrule
Within-group & $0.999$ & $0.010$ \\
Across-group & $0.053$ & $0.223$ \\
\bottomrule
\end{tabular}
\caption{Cosine similarity between encoder columns $W_{:,i}$ and $W_{:,j}$ in the paired
regime. The within-group value of $0.999$ confirms that each pair collapses onto a single
hidden direction.}
\label{tab:tms-paired-cosine-similarity}
\end{table}

\end{document}